\newif\ifblacktext
\blacktextfalse
\ifblacktext
  \PassOptionsToPackage{monochrome}{xcolor}
\fi

\documentclass[10pt,twocolumn,letterpaper]{article}

\usepackage[pagenumbers]{cvpr} %

\usepackage{amsmath,amsfonts,bm}

\def\eqref#1{equation~\ref{#1}}

\def\1{\bm{1}}

\def\rmK{{\mathbf{K}}}

\def\rmR{{\mathbf{R}}}

\def\rmV{{\mathbf{V}}}

\def\vtheta{{\bm{\theta}}}

\def\vt{{\bm{t}}}

\def\vx{{\bm{x}}}

\def\mI{{\bm{I}}}

\DeclareMathAlphabet{\mathsfit}{\encodingdefault}{\sfdefault}{m}{sl}
\SetMathAlphabet{\mathsfit}{bold}{\encodingdefault}{\sfdefault}{bx}{n}

\def\gL{{\mathcal{L}}}

\newcommand{\R}{\mathbb{R}}

\newcommand{\fullname}{SyncStream: Implicit Two-View Video Streaming}
\newcommand{\shortname}{SyncStream\xspace}

\newcommand{\runin}[1]{\par\smallskip\noindent\textbf{#1}\enspace}
\newcommand{\subrunin}[1]{\par\noindent\textit{#1}\enspace}

\newif\ifrefinedredirector
\refinedredirectortrue
\ifdefined\REFINEDREDIRECTOR \refinedredirectortrue \fi

\newif\ifreveal
\revealfalse
\ifdefined\REVEAL \revealtrue \fi
\makeatletter
\DeclareRobustCommand{\reveal}{\ifreveal\expandafter\@secondoftwo\else\expandafter\@firstoftwo\fi}
\DeclareRobustCommand{\grandonly}{\ifreveal\expandafter\@firstofone\else\expandafter\@gobble\fi}
\DeclareRobustCommand{\nowonly}{\ifreveal\expandafter\@gobble\else\expandafter\@firstofone\fi}
\makeatother

\usepackage{tikz}
\definecolor{srccamcolor}{HTML}{2B5A9B}
\definecolor{tgtcamcolor}{HTML}{BC763D}
\DeclareRobustCommand{\camwedge}[1]{\tikz[baseline=0pt]{%
  \filldraw[draw=#1, fill=#1!45, line width=0.35pt, line join=round]
    (0,0) -- (-0.235em,0.68em) -- (0.235em,0.68em) -- cycle;
  \draw[#1, line width=0.8pt, line cap=round] (-0.235em,0.68em) -- (0.235em,0.68em);}}
\DeclareRobustCommand{\srccam}{\camwedge{srccamcolor}\xspace}
\DeclareRobustCommand{\tgtcam}{\camwedge{tgtcamcolor}\xspace}

\usepackage{microtype}

\usepackage{placeins}
\usepackage{titletoc}



\definecolor{cvprblue}{rgb}{0.21,0.49,0.74}
\usepackage[pagebackref,breaklinks,colorlinks,allcolors=cvprblue]{hyperref}

\def\confName{CVPR}
\def\confYear{2027}

\title{\fullname}

\author{Edward Bartrum\\
University College London
\and
Wonbong Jang\\
Independent Researcher
\and
Iasonas Kokkinos\\
Imperial College London
\and
Jong Chul Ye\\
KAIST
}

\begin{document}

\twocolumn[{%
\renewcommand\twocolumn[1][]{#1}%
\maketitle
\iftoggle{cvprfinal}{%
  \vspace*{-14pt}%
  {\centering\href{https://ebartrum.github.io/syncstream}{\texttt{https://ebartrum.github.io/syncstream}}\par}%
  \vspace*{8pt}%
}{}
\vspace*{-5.5pt}
\begin{center}
\centering
\captionsetup{type=figure}
\providecommand{\teaserexample}{quartet}
\includegraphics[width=\textwidth]{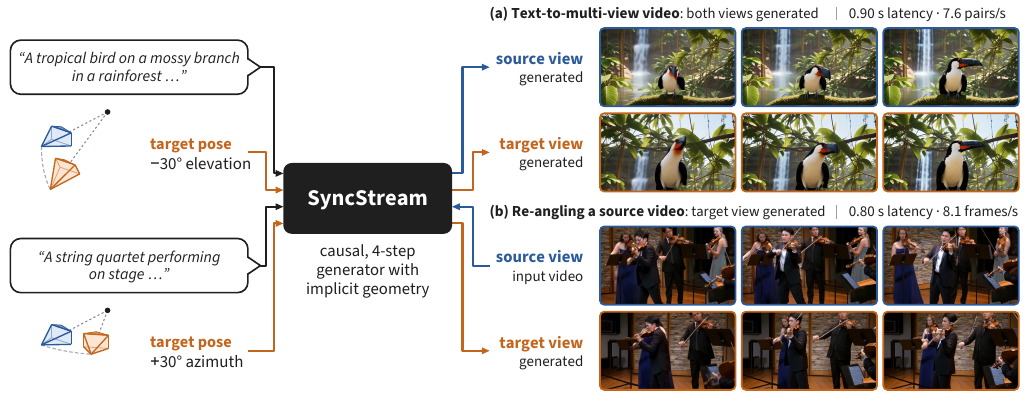}
\captionof{figure}{
\shortname{} generates two synchronised views from a text prompt or renders an existing video from a new camera angle.
The same causal model processes the two views jointly without reconstructing the scene at inference.
On one NVIDIA B200, \shortname{} generates 7.6 frame pairs per second from text and re-angles video at 8.1\,fps, opening the door to real-time streaming.}
\label{fig:teaser}
\end{center}
\vspace{4.03pt}

}]

{\renewcommand{\thefootnote}{}\footnotetext{Work done whilst Edward was a visiting PhD researcher at KAIST.}}
{\renewcommand{\thefootnote}{}\footnotetext{Correspondence: \texttt{edward.bartrum.18@ucl.ac.uk}.}}

\newcommand{\mycomment}[1]{}

\begin{abstract}
We introduce \shortname, an implicit few-step model that streams synchronised two-view video: two views
of one dynamic scene, generated jointly in four denoising steps per chunk, with the
first frames ready in about a second.
One network streams both text-to-two-view generation and video re-angling, which existing streaming methods
treat separately. It reconstructs no scene geometry at inference: a 3D network is used only in training,
to reward the relative pose of the generated views.
Training combines DMD distillation from a bidirectional two-view teacher with GRPO on the relative
pose reward.
With fixed cameras, the student has lower pose error
than its teacher and produces an 81-frame two-view video 24$\times$ faster, and the reward, although defined on
the first frame only, improves pose accuracy over the whole video.
On text-to-multi-view generation, \shortname{} is more pose-accurate than the reconstruction-based
MV-Forcing at two and a half times its steady-state frame rate, also on videos twice its training length.
For video re-angling, \shortname{} is fully auto-regressive, is not conditioned on future source-view
frames, and has the lowest camera error and processing time of the compared implicit methods.

\end{abstract}

\section{Introduction}
\label{sec:introduction}
\mycomment{
Reasoning about a 4D environment inherently requires imagining
future world states from multiple viewpoints, and as such is a key capability
of 4D world models,
and a valuable technique for virtual filming.
Nevertheless, despite rapid advances in single-view video generation,
the multi-view setting remains challenging.

Underlying these challenges is that video diffusion models are trained to look plausible, not to
depict one consistent 3D scene. A second, synchronised view makes the geometry observable, but almost
all real video is monocular. The explicit way to obtain the missing view is to lift the video to a
3D or 4D point cloud with estimated depth, re-render or warp it to the new camera, and use the
result to condition or guide a video diffusion
model~\cite{yu2025trajectorycrafter,you2024nvs,lin2026vista4d}. The generative step fills in
unseen regions, but the output stays tied to the reconstruction: depth errors
carry into the render, which recent work counters by training on
imperfect reconstructions~\cite{lin2026vista4d}, and the reconstruction has to be computed before
any frame is generated. Conditioning the video model on the camera pose alone removes explicit
reconstruction; the question is then whether the two views still agree geometrically.

Recent works~\cite{bai2025syncammaster,bai2025recammaster,huang2025spacetimepilot}
have shown that flow-based video
models can learn to implicitly
reason about 4D spatiotemporal
correspondences,
enabling multiview consistent video generation
without explicit 3D representations.
However, these models are
generally limited to slow bidirectional generation,
where self-attention operations are applied
over all frames and the whole camera trajectory
at once.

In contrast, in the auto-regressive streaming setting,
the model cannot see future frames or camera conditions,
which makes implicit geometry more challenging.
A recent method, MV-Forcing~\cite{fiebelman2026mv}
tackles few-step AR multiview video generation
using a 4D reconstruction model applied at
chunkwise generation steps, to serve as
a geometric bridge.
Furthermore, the model
generates views sequentially,
making it even slower at inference time.
These speed constraints are a hindrance in real-world
latency-critical applications.

In this work, we introduce a fully
implicit model for 
auto-regressive 2-view
video generation,
for both source-video
and text-prompt conditioning signals.

We start by finetuning a state-of-the-art
video re-angling method ~\cite{bai2025recammaster},
extending it to support
both video-re-angling and text-to-multi-view
video tasks. We then transfer our trained parameters into an autoregressive
long video generator, whilst re-indexing
RoPE positions of each generated chunk to preserve
teacher model's learned prefix, providing a
strong initialisation for few-step distillation.
We apply
DMD to distill our model into
a fast, few-step AR variant,
and finally employ
a novel cross-view reward function
on single--chunk outputs,
to improve our model's
pose-accuracy via Flash-GRPO \cite{he2026flash}.
Our full method is detailed in Section \ref{sec:method}.

We validate our method
with a range of experiments demonstrating that our model
offers competitive camera-pose adherence, cross-view consistency,
whilst streaming at 2.5$\times$ the frame rate of explicit-cache generation
(\cref{tab:streaming}). A comprehensive
ablation study confirms the effectiveness of our
individual method designs.

In summary, our contributions are the following:
\begin{itemize}
\item We demonstrate that fully implicit geometry is sufficient for
	auto-regressive multi-view video generation
    \item We propose a RoPE layout strategy which seamlessly
	    transfers the teacher model's cross-view
	    generation capability to the AR setting
    \item We introduce a novel
    DMD + GRPO training strategy for long multi-view
    video generation
\end{itemize}
}

Video models now generate convincing footage from text, and can restyle or edit a given video.
Their outputs, however, are mostly monocular.
Multi-camera coverage of a performance, or the camera rigs of robots and VR, need synchronised
footage of one scene from several calibrated cameras, which is costly to capture.
Two generative tasks supply it:
\emph{text-to-multi-view generation} produces all the views from a prompt;
\emph{video re-angling} takes an existing video and generates the same event from a second camera.
Previous work treats the two separately.
Both tasks require the views not only to look convincing but also to agree: two individually
convincing views can still show different motions or layouts.
In addition, causal and fast generation allows long videos and makes live use possible.

Prior work secures agreement between views in two ways.
Explicit methods reproject the given video through estimated geometry, a depth map or a
4D point cloud, to the new camera, and let a video diffusion model complete
the result~\cite{yu2025trajectorycrafter,you2024nvs,lin2026vista4d}; the new view inherits the consistency
of the reconstruction, and with it its errors and the cost of computing it before any frame is generated.
Implicit methods~\cite{bai2025syncammaster,bai2025recammaster,huang2025spacetimepilot}
condition a flow-based video model on the camera pose and learn the correspondence between
views from data, without relying on an explicit 3D representation.
They are also lean: the generator is a single transformer, with no second system to combine with it,
which we expect to make them easier to scale and to adopt in practice. However, they denoise a whole clip
at a time, attending over all of its frames and cameras at once.
MV-Forcing~\cite{fiebelman2026mv} brings
multi-view generation to the few-step auto-regressive setting, but secures agreement with a 4D
reconstruction model applied at each chunk and generates the views sequentially, at a
cost in speed. We ask whether the implicit route, with no reconstruction at all at inference time, can stream both views
together.

We introduce \shortname, an implicit auto-regressive model that handles both tasks in this setting.
From a prompt, it generates two synchronised streams jointly, the second camera at a requested pose
relative to the first.
From a supplied video, from a static camera in our setting, it generates the second view only, processing incoming source
chunks without requiring future source frames. Doing both in a single streaming model is a strength in its
own right: existing streaming methods address one task or the other. The two views of each chunk are denoised together in a few
steps, sharing one key-value (KV) cache (\cref{fig:design_space}), and no reconstruction network runs at inference.

\shortname is distilled from a bidirectional teacher, which has to cover what a causal student
generates. The released ReCamMaster~\cite{bai2025recammaster} re-angles a given video and assumes that the two
cameras coincide on the first frame, so we adapt it for joint text-to-two-view generation and for cameras that
start apart, and distil it with DMD into a few-step student that keeps its two-view token layout. Neither flow
matching nor distillation measures the pose that the generated views realise, and both the teacher and the
distilled student under-rotate. We therefore post-train the student with Flash-GRPO~\cite{he2026flash},
rewarding the relative pose that a geometric foundation model estimates between its two views.
The reward scores pose alone and costs some frame quality, so a final DMD stage from the post-trained
student restores it while keeping most of the pose gain.

Training the teacher and the student's causal initialisation on short clips, of one to three chunks,
markedly lowers the student's camera error. The reward looks only at the first frame of the first chunk, yet
the student's gain in azimuth persists to the last frame, and its mean rotation error falls.

In our experiments (\cref{sec:results}), with a fixed relative camera,
\shortname has lower rotation and translation error than MV-Forcing at
2.5$\times$ its steady-state frame rate and less than half its latency,
and keeps its advantage on videos twice as long as
its training window.
It also has lower pose error than its own 50-step bidirectional
teacher.
When re-angling a real static-camera video to a different viewpoint,
it has the lowest
camera error and the shortest total processing time of the compared implicit methods.

\section{Background and Related Work}
\begin{figure*}[t]
\begin{center}
\providecommand{\inferencefigure}{inference}
\includegraphics[width=\textwidth]{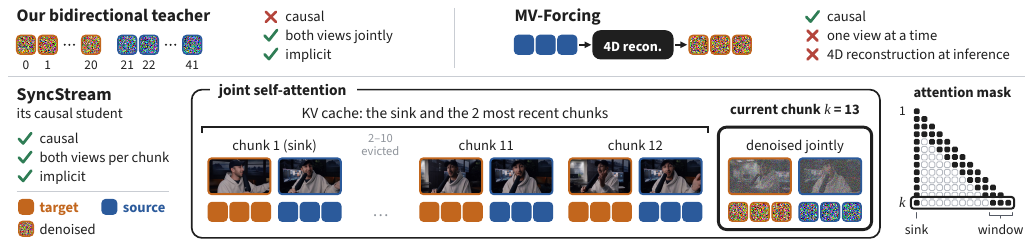}
\end{center}
\caption{\textbf{Token layout and attention at inference.}
\emph{Top:} our bidirectional teacher, fine-tuned from ReCamMaster~\cite{bai2025recammaster}, jointly denoises 21 target and 21 source latent
frames, with corresponding frames being 21 RoPE positions apart; MV-Forcing~\cite{fiebelman2026mv} generates one
view at a time, with a 4D reconstruction in between.
\emph{Bottom:} \shortname, its causal student, generates 3 latent frames of each view per chunk, with the same offset of 21.
The current chunk attends to itself and to the KV cache; the mask on the right shows the frames being attended to over consecutive chunks. Text-to-two-view generation is shown: both views of
the current chunk are denoised (textured squares).}
\label{fig:kv_cache}\label{fig:design_space}
\end{figure*}

\label{sec:related_work}
\label{sec:preliminaries}

\runin{Few-step auto-regressive video generation.}
\label{sec:method:prelim_sgf}
Video diffusion and flow models apply a DiT~\cite{peebles2023scalable} in a spatio-temporally compressed latent
space~\cite{yang2024cogvideox,wu2025hunyuanvideo,hacohen2024ltx,wan2025wan}; they reach
impressive visual quality but most need many sampling steps, which precludes real-time synthesis.
One line of work extends generation along time through per-frame noise schedules or rolling
windows~\cite{chen2024diffusion,kim2024fifo,ruhe2024rolling}; another distils generators into few-step
variants~\cite{shaul2026parallel,yin2025slow,huang2026self,zhu2026causal}.
Among the latter, distribution matching distillation (DMD)~\cite{yin2024onestep,yin2024improved}
distils a multi-step teacher into a few-step generator by minimising the reverse KL divergence
between their output distributions.
Self Forcing~\cite{huang2026self} applies it to auto-regressive generation, training the student on its own
rollouts, in which each chunk attends to the KV cache of the earlier chunks.
Self Gradient Forcing~\cite{zhuang2026self} makes the cached keys and values differentiable, so that the
losses of future chunks also supervise how the context is written, which addresses appearance drift across
long video rollouts. SGF+~\cite{su2026sgf+} splits the generator into a denoiser and a context writer with
separate weights, trained jointly by the DMD loss.

\runin{Multi-view video generation.}
\label{sec:method:architecture}
CVD~\cite{kuang2024collaborative} and SynCamMaster~\cite{bai2025syncammaster} generate short,
synchronised videos with multiple frozen copies of a video denoising backbone, connected by a
trained cross-view synchronisation module and conditioned on the relative camera poses.

\runin{Implicit re-angling.}
ReCamMaster~\cite{bai2025recammaster}, our starting point, is a flow-based re-angling model; its released
implementation is built on Wan~\cite{wan2025wan}. It denoises the 21 latent frames (81 RGB frames) of a target video
$\rmV_{\text{tgt}}$, conditioned on a source video $\rmV_{\text{src}}$ and a relative camera trajectory
$\{\mathtt{cam}_i\}_{i=0}^{20}$, one camera per latent frame.
Both views are processed by a single transformer: its input is the 21 noisy target latent frames
followed by the 21 source latent frames, and through its rotary positional encodings
(RoPE)~\cite{su2024roformer} the model learns that two
latent frames 21 temporal positions apart are two views of the same moment in time
(\cref{fig:design_space}, top left).
Each camera, an extrinsics matrix in $\R^{3 \times 4}$, is embedded by a learnable camera encoder and added
to the features of its latent frame in each DiT block, before self-attention.
SpaceTimePilot~\cite{huang2025spacetimepilot} adds disentangled control over camera pose and
the flow of time,
and can extend to longer videos by chaining 81-frame segments auto-regressively; ReDirector~\cite{park2026redirector} handles variable-length input videos; and
CameraAnything~\cite{li2026cameraanything} adds camera-intrinsics editing and multi-shot
transitions.

\par\noindent\textbf{Explicit re-angling} methods instead estimate geometry, a depth map or a 4D point cloud, from the source video and condition
synthesis on its reprojection to the novel
view~\cite{yu2025trajectorycrafter,you2024nvs,lin2026vista4d}; they are sensitive to the
accuracy of the reprojection, which breaks down under extreme viewpoint changes.

\runin{Auto-regressive multi-view generation.}
Few prior works have explored synchronised video generation from text using auto-regressive synthesis.
MV-Forcing~\cite{fiebelman2026mv} is auto-regressive along both the view and temporal axes,
generating one view at a time and conditioning each on a render from a 3D reconstruction model (CUT3R~\cite{wang2025cut3r}).
We generate both views jointly, without any
recourse to inference-time 3D reconstruction
networks,
and stream at 2.5$\times$ MV-Forcing's frame rate.

\runin{Auto-regressive re-angling.}
World in World~\cite{song2026world} enables auto-regressive exploration of a given input video.
It builds its conditioning from the input video with depth and reprojection,
whereas our model uses no explicit geometry at inference.
FlashRender~\cite{park2026flashrender} is a distilled few-step re-angler.
It denoises all frames of a clip together, and so does not
generate auto-regressively.
Multi-view world models such as MultiWorld~\cite{wu2025multiworld} and MIRA~\cite{hu2026multiplayer}
simulate several views conditioned on images or past frames and on actions; we generate
from text or from a source video.

\runin{GRPO and geometric rewards.}
\label{sec:method:prelim_grpo}
Group relative policy optimisation (GRPO)~\cite{shao2024deepseekmath} fine-tunes a generative model with a
non-differentiable reward and no value network. For each input condition, the policy samples a group of $K$
outputs with different noise seeds, which a reward function scores as $\{r_k\}_{k=1}^{K}$; each output
receives the group-relative advantage
\begin{equation}
  A_k = \frac{r_k - \mathrm{mean}\big(\{r_l\}_{l=1}^{K}\big)}
             {\mathrm{std}\big(\{r_l\}_{l=1}^{K}\big)}.
  \label{eq:grpo_adv}
\end{equation}
The policy is updated to raise the likelihood of outputs with positive advantage and lower that of outputs
with negative advantage, whilst staying close to a reference policy via a KL penalty.
Flow-GRPO~\cite{liu2026flow} and DanceGRPO~\cite{xue2025dancegrpo} extend GRPO to flow-matching models by
sampling them stochastically, so that each denoising step has a log-likelihood.
Flash-GRPO~\cite{he2026flash} trains on a single denoising timestep per group, shared by its $K$ rollouts,
and rescales the gradient by a timestep-dependent factor (\emph{temporal gradient rectification}).
VGGRPO~\cite{an2026vggrpo} post-trains a video generator with GRPO in latent space, using
geometry-based rewards, and Geo-Align~\cite{li2026geo} applies metric-geometry rewards to
camera-controlled re-rendering. We use a reward on the relative pose of the two generated
views to post-train a causal student.

\begin{figure*}[t]
\centering  %
\includegraphics[width=\textwidth]{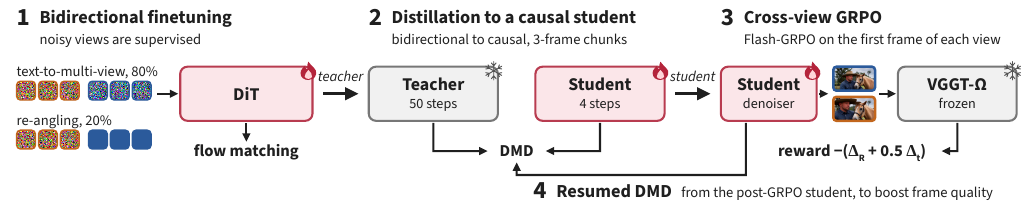}
\caption{\textbf{The four training stages of \shortname.}
\emph{(1)}~The released ReCamMaster model is finetuned bidirectionally on text-to-multi-view steps
(80\%; both views noised and supervised) and re-angling steps (20\%; the clean source view is the
condition and only the target view is supervised).
\emph{(2)}~This teacher is distilled with DMD into a few-step, chunkwise auto-regressive student
which, following SGF+~\cite{su2026sgf+}, consists of a denoiser and a context writer.
\emph{(3)}~The denoiser is finetuned with Flash-GRPO~\cite{he2026flash} on rollouts of the first
chunk: VGGT-$\Omega$ estimates the relative pose of the two views from their first frames, and the
reward penalises the rotation and translation error of that pose (\cref{eq:grpo_reward}).
\emph{(4)}~DMD is resumed from the post-trained student, with the teacher
and critic of stage (2), to boost frame quality.
}
\label{fig:training}
\end{figure*}

\section{Method}
\label{sec:method}

\runin{Problem setting.}
The inputs to our method are
a text prompt $p$, and a
camera trajectory
consisting of camera
extrinsics $\{\mathtt{cam}_i\}_{i \geq 0}$.
Our goal is to auto-regressively generate
2 multi-view consistent
video streams, a source view $\hat{\rmV}_{\text{src}}$ and a target
view $\hat{\rmV}_{\text{tgt}}$ (a hat marks a generated video),
such that at each latent frame $i$, the
relative pose observed between the
2 RGB streams equals $\mathtt{cam}_i$.
Our method can also take the source video
$\rmV_{\text{src}}$ as input, in which case only
$\hat{\rmV}_{\text{tgt}}$ is generated,
re-angling it along the camera trajectory.
We call these settings text-to-multi-view generation and re-angling.
In both settings the source camera is static, and camera motion enters only through the target camera's pose relative to it; the paired data we train on has this form (\cref{sec:method:training}).

\runin{Overview.}
\shortname generates the two views of each chunk together: a single causal denoiser processes both at
each of its few denoising steps, and the views share one KV cache (\cref{fig:kv_cache}).
Starting from the publicly released ReCamMaster~\cite{bai2025recammaster},
we first fine-tune a bidirectional teacher for both tasks, then distil it into a few-step
auto-regressive student that keeps its two-view layout, post-train the student with GRPO
and a cross-view geometric reward, and finally restore its frame quality with a further DMD stage.
\cref{fig:training} shows our four training stages.

\subsection{Stage 1: Bidirectional Fine-tuning}
\label{sec:method:training}

The released ReCamMaster model is trained for video re-angling, on relative camera
trajectories which always start from matching source-target view cameras on frame 0.
We fine-tune it to add SynCamMaster~\cite{bai2025syncammaster}-style text-to-multi-view video generation
and trajectories which do not start from matching source-target cameras,
so that it can score what our few-step student generates during distillation.
We also include short clips of one to three chunks when training the teacher and the student's
causal initialisation (\cref{tab:ablation}).

We combine several paired-video datasets, containing
fixed-camera video pairs (both views have a fixed camera)
and time-varying camera video pairs (the source view is static or near-static
and the target view's pose varies).

We mix text-to-multi-view training steps (both views noisy) and
re-angling steps (source view clean, target view noisy).
We train with the standard flow matching loss~\cite{lipman2023flow}, on the target view in re-angling
steps and on both views in text-to-multi-view steps.
Further training details are in \cref{sec:appendix:teacher}.

\subsection{Stage 2: Few-step AR model}
\label{sec:method:student}
We then distill our bidirectional teacher into
a chunkwise autoregressive student that keeps its two-view token layout.

\runin{Two-view chunks and KV cache.}
Each chunk consists of 
three synchronised latent
frames of each view,
concatenated along the frame axis.
Corresponding latent frames of the target and source views
keep the RoPE temporal positions $j$ and $j + 21$
of the bidirectional model.

The student generates both views
jointly, chunk by chunk,
in a few denoising steps. Following Self Forcing~\cite{huang2026self},
self-attention over each chunk attends to the cached keys and values of both views,
and the cache is updated after the final denoising step.
At inference, each chunk attends to the KV cache of the two most recent chunks and of a sink
chunk, the first chunk of the video. Following SGF+~\cite{su2026sgf+}, the attended window is
re-indexed to contiguous temporal positions, so it always reads as one clip of 12 latent frames
per view (\cref{fig:kv_cache}).
In re-angling, only the current source chunk is needed; future source frames are not inputs.

\runin{Denoiser and context writer.}
Following SGF+, our few-step generator $G_\vtheta$ consists of two networks with separate
weights, a denoiser $D$ and a context writer $C$, with parameters $\vtheta = [\vtheta_D, \vtheta_C]$.
The current chunk $\vx$ consists of its target and source views,
$\vx_{t_n} = [\vx^{\text{tgt}}_{t_n} ; \vx^{\text{src}}_{t_n}]$ at timestep $t_n$.
In text-to-multi-view generation, both
$\vx^{\text{tgt}}_{t_n}$ and $\vx^{\text{src}}_{t_n}$
are noised, %
but in re-angling mode, only the target
view is noised whilst the source is clean; \cref{eq:student_sampler} below and the policy of
\cref{eq:grpo_policy} then act on the target coordinates only, and the source chunk is passed clean to the context
writer.
The denoiser generates $\vx$ in $N = 4$ denoising steps.
At each timestep $t_n$ it predicts the clean chunk,
$\hat{\vx}_0 = D(\vx_{t_n}, t_n)$, and re-noises it at noise level $\sigma_{n+1}$ for timestep $t_{n+1}$,
\begin{equation}
  \vx_{t_{n+1}} = (1 - \sigma_{n+1})\, \hat{\vx}_0 + \sigma_{n+1}\, \bm{\epsilon},
  \qquad \bm{\epsilon} \sim \mathcal{N}(\mathbf{0}, \mI).
  \label{eq:student_sampler}
\end{equation}
The final prediction,
$\vx_0 = D(\vx_{t_N}, t_N)$, is the generated two-view chunk.
The context writer then runs once on it; its keys and values $C(\vx_0, 0)$ update the KV cache.

\runin{Causal initialisation.}
The student's initial weights combine our model with a pretrained few-step causal video model.
First, an autoregressive stage adapts the bidirectional teacher to chunkwise causal generation: starting
from the teacher's weights, we train it with teacher forcing, each chunk of 3 latent frames attending to
the clean previous chunks with the two-view layout described above.
It trains only on short clips of one to three chunks~(\cref{sec:appendix:teacher}) and on four-chunk windows that match the student's inference context (a sink chunk plus three consecutive later chunks).
We then take every weight of the pretrained SGF+ generator,
in both its denoiser and its context writer, except the layers that our stages train: the self-attention
layers, which carry the cross-view attention, and the camera encoder and projector, which SGF+ does not
have. These come from the autoregressive stage and are copied into both networks. All camera
conditioning and cross-view attention in the student therefore comes from our training, while SGF+, a
single-view model without camera input, supplies the remaining weights and its few-step, causal
generation prior. 
\cref{fig:hybrid_init} in the appendix illustrates how these weights are assembled.

\runin{Distillation.}
From this initialisation,
we now distil the bidirectional teacher into
the few-step causal student with DMD~\cite{yin2024onestep,yin2024improved}, with two views per
chunk.
As in the other training stages, we use 80\% text-to-multi-view steps, and 20\% re-angling
steps. On text-to-multi-view steps both views of the chunk are generated by the student and scored by the teacher,
whereas on re-angling steps only the
target view is generated, with the
source chunk given clean.
We follow the SGF+ recipe,
using the context writer to commit each chunk to the KV cache.
A second teacher-forcing pass carries the DMD gradient into the writer too.
Our model's trainable modules are the same as other phases; these
are trainable for the generator, critic and context writer.
All other parameters are frozen.
Our frozen bidirectional teacher, evaluated with classifier-free guidance~\cite{ho2022classifier} of scale 4, provides the real score,
on 81 frame student rollouts.
On re-angling steps, we sample
clean source video from our static-camera subset of UltraVideo~\cite{xue2025ultravideo}
(\cref{sec:appendix:dataset_details}).
On text-to-multiview steps we use
the same dataset mix to
sample text prompts
as in other training stages.
Note that the DMD training
stage does not require ground truth target video.
We therefore sample camera trajectories
from a custom distribution which combines static offsets and target
cameras moving at a fixed speed (these details, as well as
optimisation settings are in \cref{sec:appendix:dmd_trajectories}).

\begin{figure*}[t]
\centering
\includegraphics[width=\textwidth]{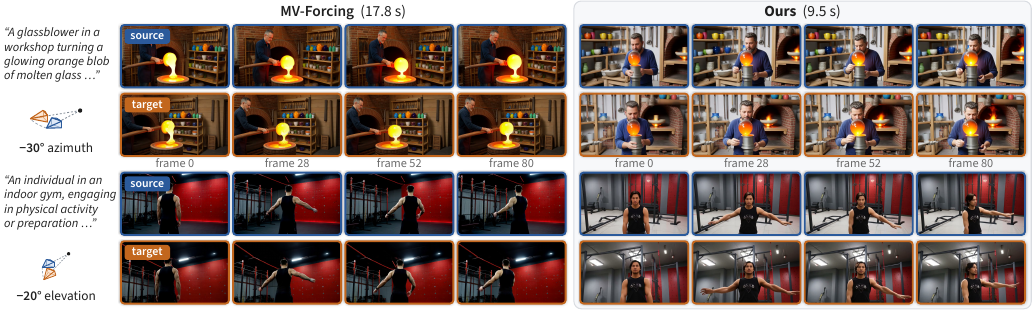}
\caption{Text-to-multi-view video with fixed cameras, compared with MV-Forcing~\cite{fiebelman2026mv} on two
held-out prompts, with matching requested pose for both methods. In the azimuth example (top), both target views turn
towards the other side of the furnace, but MV-Forcing's turns less than requested. In the elevation example (bottom),
\shortname's target view drops below the source camera to look up at the person, bringing the ceiling lights into view,
whereas MV-Forcing's target view tilts only about half as far.}
\label{fig:qual_t2mv_mvf}
\end{figure*}

\subsection{Stage 3: Cross-View GRPO}
\label{sec:method:grpo}

DMD matches the teacher's output distribution and has no term that measures the
realised pose, and the distilled student still under-rotates: asked for 30$^\circ$ of azimuth it falls short by a
median of about 15$^\circ$ (\cref{fig:teacher_student_pose}), and on some prompts it renders
the target view as a near-copy of the source (\cref{fig:qual_grpo}).
We therefore post-train the denoiser with GRPO~\cite{shao2024deepseekmath} (\cref{sec:method:prelim_grpo}),
rewarding the realised relative pose, as estimated by a geometric foundation model.

\subsubsection{Rollouts}
As in previous training stages, we randomly
perform either text-to-multi-view or re-angling
training steps during GRPO.
Following Flash-GRPO~\cite{he2026flash},
at each training step, we
sample input conditions:
a text prompt $p$ from our training captions, 
a single-chunk (3 latent frames) relative
camera trajectory $\{\mathtt{cam}_i\}_{i=0}^{2}$,
and on re-angling steps, the first chunk of a source video $\rmV_{\text{src}}$.
Using these conditions, we sample a group of $K$ rollouts $\{\vx^{(k)}\}_{k=1}^{K}$ of the first chunk
from the student with \cref{eq:student_sampler} and $K$ different noise seeds.

\subsubsection{Policy and reward}
The first 3 steps of \cref{eq:student_sampler} are stochastic policy steps:\begin{equation}
  \pi_\vtheta(\vx_{t_{n+1}} \mid \vx_{t_n})
    = \mathcal{N}\big((1 - \sigma_{n+1})\, D(\vx_{t_n}, t_n),\ \sigma_{n+1}^2 \mI\big).
  \label{eq:grpo_policy}
\end{equation}
For brevity, we omit the conditioning on $p$ and the cameras.
Note that
the final step which returns $\vx_0$ is deterministic, with $\sigma = 0$,
and so is not a policy step.

The reward uses VGGT-$\Omega$~\cite{wang2026vggt} as a geometric oracle.
Given a generated two-view chunk $\vx$, we decode each view, take
the first frames $f_{\text{src}}$ and $f_{\text{tgt}}$, and pass them to VGGT-$\Omega$ in a single
forward pass, obtaining two estimated cameras that share one coordinate frame and one scale.
From the two extrinsics we compute the observed pose of the target camera
relative to the source camera, $(\hat{\rmR}, \hat{\vt})$, and compare it with the requested
pose $\mathtt{cam}_0 = (\rmR^{*}, \vt^{*})$. The reward is
\begin{equation}
  r = -\big(\Delta_{\rmR} + w\, \Delta_{\vt}\big), \qquad w = 0.5,
  \label{eq:grpo_reward}
\end{equation}
where $\Delta_{\rmR}$ is the geodesic distance between the requested and estimated rotations,
and $\Delta_{\vt}$ is the angle between the requested and estimated translation directions,
both in degrees.
We compare translation directions only, since the
scale of VGGT-$\Omega$'s reconstruction is arbitrary.

\subsubsection{Objective.}
From the rewards $r_k$ we compute the group-relative advantages $A_k$ (\cref{eq:grpo_adv}),
choose a policy step $n \in \{1, 2, 3\}$ uniformly at random, shared by all $K$ rollouts, and minimise
\begin{equation}
  \begin{aligned}
    \gL(\vtheta_D) = \frac{1}{K}\sum_{k=1}^{K} \Big[ &-\frac{A_k}{\lambda_n}
      \log \pi_\vtheta\big(\vx^{(k)}_{t_{n+1}} \mid \vx^{(k)}_{t_n}\big) \\
      &+ \beta\, D_{\mathrm{KL}}\big(\pi_\vtheta \,\|\, \pi_{\text{ref}}\big) \Big].
  \end{aligned}
  \label{eq:grpo_loss}
\end{equation}
where $\pi_{\text{ref}}$ is the frozen DMD-trained student, $\beta$ weights the KL term, and
$\lambda_n = (1 - \sigma_{n+1})/\sigma_{n+1}$ is Flash-GRPO's temporal gradient rectification
for our sampler, which removes the timestep-dependent scale of the gradient.

Only the denoiser's parameters $\vtheta_D$ are updated; the context writer plays no role in
single-chunk generation and stays frozen.
The exact error definitions, hyperparameters and remaining details are in \cref{sec:appendix:grpo}.

\subsection{Stage 4: Frame-quality DMD}
\label{sec:method:fq_dmd}
The reward of \cref{eq:grpo_reward} scores only the relative pose of the two views, and GRPO trades a little
visual quality for camera accuracy (\cref{tab:ablation}). %
We therefore continue DMD from the GRPO checkpoint
to refine the frame quality, with the teacher, critic, data mixture and camera distribution of Stage 2 unchanged.
The frozen teacher provides the real score, so this stage pulls the frames back towards the teacher's output
distribution, while most of the pose accuracy that GRPO adds is kept (\cref{sec:results:quantitative}).
The network and the sampler do not change, so neither do latency and generation time.
Details are in \cref{sec:appendix:fq_dmd}.

\section{Results}
\label{sec:results}

We evaluate \shortname on
synchronised multi-view video generation and video re-angling, assessing visual quality,
camera-pose adherence, cross-view consistency and generation speed.
The appendix gives the full protocols and implementation details, further ablations, and results on
longer videos, wider camera offsets and additional baselines.

\providecommand{\cmark}{\checkmark}
\providecommand{\xmark}{$\times$}
\begin{table}[t]
\caption{\textbf{Capabilities of the compared methods.} \shortname is the only text-to-multi-view method that is
auto-regressive and implicit, and one model serves both tasks. $^{\dagger}$Needs the source camera poses, estimated by
a separate network in our evaluation.}
\label{tab:capabilities}\label{fig:capabilities}
\centering
\newcommand{\capH}[2]{\begin{tabular}[b]{@{}c@{}}#1\\#2\end{tabular}}
\setlength{\tabcolsep}{3pt}
\resizebox{\linewidth}{!}{%
\begin{tabular}{@{}l ccc cccc@{}}
\toprule
& \multicolumn{3}{c}{\emph{Text-to-multiview}} & \multicolumn{4}{c}{\emph{Video re-angling}} \\
\cmidrule(lr){2-4} \cmidrule(l){5-8}
& \capH{SynCam-}{Master} & \capH{MV-}{Forcing} & \textbf{Ours} & \capH{ReCam-}{Master} & \capH{Re-}{Director} & \capH{Flash-}{Render} & \textbf{Ours} \\
\midrule
AR      & \xmark & \cmark & \cmark & \xmark & \xmark & \xmark & \cmark \\
Implicit & \cmark & \xmark & \cmark & \cmark & \cmark$^{\dagger}$ & \cmark$^{\dagger}$ & \cmark \\
\bottomrule
\end{tabular}%
}
\end{table}

\begin{table}[t]
\caption{\textbf{Text-to-multi-view video} with fixed cameras; best values in bold. The 50-step teacher is listed for reference.}
\label{tab:t2mv_fixed}
\centering  %
\footnotesize
\setlength{\tabcolsep}{4pt}
\begin{tabular}{@{}lcccc@{}}
\toprule
Metric & \begin{tabular}[b]{@{}c@{}}SynCam-\\Master~\cite{bai2025syncammaster}\end{tabular} & \begin{tabular}[b]{@{}c@{}}MV-Forcing\\\cite{fiebelman2026mv}\end{tabular} & \begin{tabular}[b]{@{}c@{}}Teacher\\(50 steps)\end{tabular} & \begin{tabular}[b]{@{}c@{}}\shortname\\(ours)\end{tabular} \\
\midrule
Aesthetic $\uparrow$ & 51.61 & \textbf{56.65} & 51.50 & 56.29 \\
Subj.\ Cons.\ $\uparrow$ & 98.20 & 97.37 & \textbf{99.08} & 98.54 \\
Dynamic $\uparrow$ & 10.50 & \textbf{26.17} & 7.67 & 11.00 \\
\midrule
RotErr $\downarrow$ & 7.45 & 7.43 & 9.17 & \textbf{6.02} \\
TransErr $\downarrow$ & 20.40 & 15.39 & 17.39 & \textbf{7.62} \\
\midrule
Mat.\ Pix.(K) $\uparrow$ & 179.01 & 229.23 & 201.17 & \textbf{241.12} \\
CLIP-V $\uparrow$ & 90.95 & 91.14 & \textbf{92.59} & \textbf{92.59} \\
\midrule
Latency (s) $\downarrow$ & 169.9 & 1.95 & 232.7 & \textbf{0.90} \\
Time (s) $\downarrow$ & 169.9 & 17.8 & 232.7 & \textbf{9.5} \\
\bottomrule
\end{tabular}
\end{table}

\begin{figure*}[t]
\centering  %
\includegraphics[width=\textwidth]{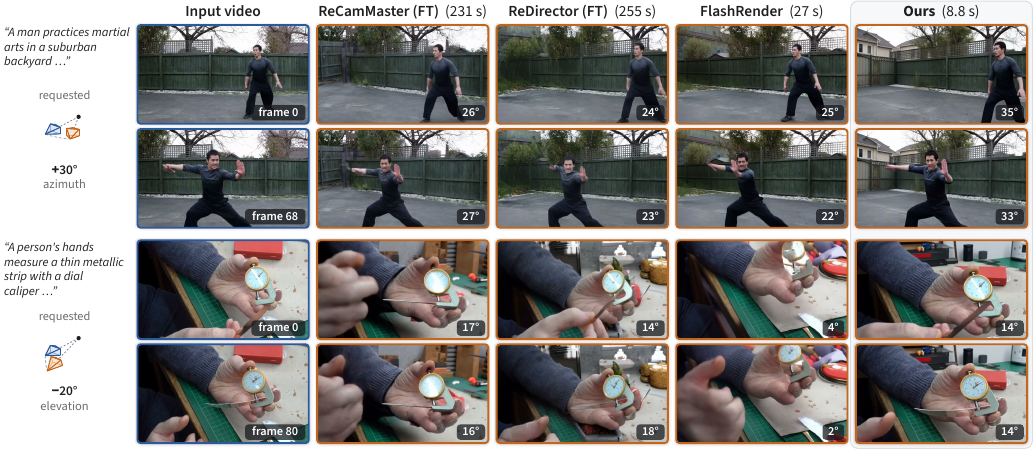}
\caption{Video re-angling of held-out real videos with a static camera (input, blue) to the
30$^\circ$ azimuth (top) and 20$^\circ$ elevation (bottom) offsets of \cref{tab:reangle}, two frames
of the 81 per video. Corner labels: the rotation between each generated frame and the
input frame, as estimated by the pose judge of \cref{tab:reangle}; in brackets, the time for one video (\cref{tab:reangle}).
On both clips \shortname rotates about as far as the two bidirectional models, in 8.8\,s instead of
231--255\,s. FlashRender, the other fast method, barely changes elevation (bottom: 4$^\circ$ and
2$^\circ$ of the requested 20$^\circ$) and alters the scene, whereas \shortname keeps the dial's
face and the red box behind the hand.
}
\label{fig:qual_reangle}
\end{figure*}

\subsection{Implementation details}
\label{sec:results:implementation}

For ReCamMaster~\cite{bai2025recammaster}, we adopt the publicly released Wan-based \cite{wan2025wan}
implementation.
We keep the base model frozen, and fine-tune its self-attention layers, camera encoder and camera projector.
Both MV-Forcing~\cite{fiebelman2026mv} and \shortname{} generate two views of $832\times480$ pixels,
with 16 FPS playback speed, following Wan2.1.
During each training stage, we use
80\% text-to-multi-view and 20\% re-angling
steps.
We combine the synthetic multi-view video dataset SynCamVideo~\cite{bai2025syncammaster},
with multi-view images (DL3DV-10K~\cite{ling2023dl3dv}) repeated on the
frame axis, and 
static-camera real videos from the UltraVideo dataset~\cite{xue2025ultravideo},
which have been augmented with homographic camera
transformations (see \cref{sec:appendix:dataset_details}).
We also use the synthetic MultiCamVideo~\cite{bai2025recammaster} and Syn4D~\cite{jiang2026syn4d} datasets.
The source view is static or near-static in all training data (see \cref{sec:appendix:dataset_details}).
In our speed testing, frames are decoded as each chunk is generated.

\begin{table}[t]
\caption{\textbf{Video re-angling} of 32 held-out real videos.
ReCamMaster and ReDirector are fine-tuned on SynCamVideo view pairs, as the released
models assume the output starts at the source camera.}
\label{tab:reangle}
\centering  %
\footnotesize
\setlength{\tabcolsep}{3pt}  %
\resizebox{\linewidth}{!}{%
\begin{tabular}{@{}lccccc@{}}
\toprule
Metric & \begin{tabular}[b]{@{}c@{}}ReCamMaster\\(fine-tuned)\\\cite{bai2025recammaster}\end{tabular} & \begin{tabular}[b]{@{}c@{}}ReDirector\\(fine-tuned)\\\cite{park2026redirector}\end{tabular} & \begin{tabular}[b]{@{}c@{}}FlashRender\\\cite{park2026flashrender}\end{tabular} & \begin{tabular}[b]{@{}c@{}}Teacher\\(50 steps)\end{tabular} & \begin{tabular}[b]{@{}c@{}}\shortname\\(ours)\end{tabular} \\
\midrule
Aesthetic $\uparrow$ & 50.46 & 48.42 & \textbf{51.74} & 50.80 & 51.53 \\
Imaging $\uparrow$ & 63.94 & 62.70 & 64.20 & 64.49 & \textbf{66.22} \\
Subj.\ Cons.\ $\uparrow$ & \textbf{95.89} & 95.31 & 95.14 & 94.90 & 94.76 \\
\midrule
RotErr $\downarrow$ & 9.26 & 11.52 & 9.45 & 8.98 & \textbf{6.05} \\
TransErr $\downarrow$ & 22.95 & 21.38 & 18.74 & 21.44 & \textbf{12.55} \\
\midrule
Mat.\ Pix.(K) $\uparrow$ & 207.32 & 173.82 & 222.79 & 217.71 & \textbf{243.63} \\
CLIP-V $\uparrow$ & 87.90 & 86.28 & \textbf{89.71} & 88.09 & 88.80 \\
\midrule
Latency (s) $\downarrow$ & 231.2 & 255.4 & 27.1 & 231.1 & \textbf{0.80} \\
Time (s) $\downarrow$ & 231.2 & 255.4 & 27.1 & 231.1 & \textbf{8.8} \\
\bottomrule
\end{tabular}%
}
\end{table}

\begin{figure*}[tp]
\begin{center}
\includegraphics[width=\textwidth]{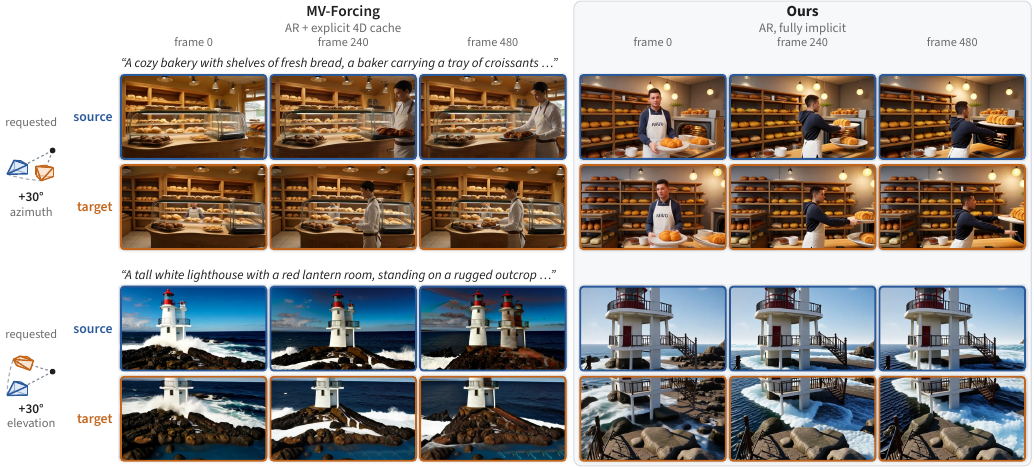}
\end{center}
\caption{Long text-to-multi-view generation with fixed cameras: 30\,s streams.
We show frames 0, 240 and 480, comparing \shortname with MV-Forcing~\cite{fiebelman2026mv}. In the bakery (top),
note that a second person appears behind the counter in MV-Forcing's target view but not in its source view. For the
elevated target camera (bottom), note that MV-Forcing's target view tilts less than requested and a second lighthouse
appears in its source view, whilst \shortname's two views stay consistent in both examples.}
\label{fig:qual_long}
\end{figure*}

\subsection{Evaluation protocol}
\label{sec:results:protocols}

\cref{fig:capabilities} compares the capabilities of \shortname with those of the prior methods for each task.
We evaluate fixed-camera text-to-multi-view generation, its long-video extension and
video re-angling against each task's prior methods, and additionally report our
bidirectional 50-step teacher, as a reference for what distillation preserves.
All rows, including the baselines, are generated and scored by us, with the baselines' official code release
(fine-tuned for fair comparison where necessary); the full protocol is in \cref{sec:appendix:eval}.

\runin{Text-to-multi-view.}
We adopt MV-Forcing's protocol~\cite{fiebelman2026mv}: its 100 text prompts, its three fixed relative camera configurations ($30^\circ$ azimuth, $20^\circ$ elevation and a camera dolly), and its evaluation code, which
estimates the relative pose between the two views at every fourth frame from GIM~\cite{shen2024gim} matches.
All rows are generated and scored by us with MV-Forcing's evaluation code; we report RotErr and TransErr
in degrees, whereas MV-Forcing's paper reports them divided by two (\cref{sec:appendix:eval}).
Each video has 2 views and 81 frames; MV-Forcing can generate further views one after another, and all comparisons here are at two views.

\runin{Video re-angling.}
We re-render 32 held-out real clips from UltraVideo~\cite{xue2025ultravideo} with static cameras
(\cref{sec:appendix:eval}) from the same
three viewpoints (96 videos per method), and compare with ReCamMaster \cite{bai2025recammaster},
ReDirector~\cite{park2026redirector}, and
FlashRender~\cite{park2026flashrender}. The pose error is measured between each output frame and the corresponding
source frame. The lenses of the source videos are unknown, so the pose estimator assumes the rig's intrinsics for
every method; errors are therefore not directly comparable with those of \cref{tab:t2mv_fixed}.
Sources with camera motion of their own are not part of this evaluation.
Two of the baselines, ReCamMaster and ReDirector, were trained for camera trajectories which start from an identity
relative pose on frame 0. We fine-tune both ReCamMaster and ReDirector for 2000 steps on SynCamVideo, whose camera pairs start
apart. FlashRender was already trained on SynCamVideo, and so we use it as released.

\runin{Metrics.}
Visual quality uses VBench~\cite{huang2024vbench}, each view scored as its own video.
View synchronisation uses MV-Forcing's matched-pixel count and CLIP-V; both are maximised by generating the
same video twice, so they are only meaningful beside RotErr.
TransErr is the angle between the estimated and requested translation directions.
Latency is the time until the first frames of both views exist, and Time that of the full 81-frame video;
for bidirectional methods the two are equal.
In re-angling, latency counts from the arrival of the first source chunk; bidirectional methods must first
receive the whole source video, and we report their processing time alone.
Our re-angling timings are measured on a streamed run: each source chunk is encoded as it arrives, and its target chunk
is generated and decoded before the next source chunk is read.
All timings are measured on one B200 with model loading excluded.

\begin{table}[t]
\caption{\textbf{Ablation} on the protocol of \cref{tab:t2mv_fixed} (FT: fine-tuning; FQ: the frame-quality DMD stage).}
\label{tab:ablation}
\centering  %
\footnotesize
\setlength{\tabcolsep}{3pt}
\resizebox{\linewidth}{!}{%
\begin{tabular}{@{}lccccc@{}}
\toprule
Metric & \begin{tabular}[b]{@{}c@{}}Teacher\\(50 steps)\end{tabular} & \begin{tabular}[b]{@{}c@{}}DMD w/o\\short-clip FT\end{tabular} & \begin{tabular}[b]{@{}c@{}}DMD with\\short-clip FT\end{tabular} & \begin{tabular}[b]{@{}c@{}}DMD + GRPO\end{tabular} & \begin{tabular}[b]{@{}c@{}}+ FQ\\(ours)\end{tabular} \\
\midrule
Aesthetic $\uparrow$ & 51.50 & \textbf{56.91} & 54.78 & 54.35 & 56.29 \\
Subj.\ Cons.\ $\uparrow$ & \textbf{99.08} & 98.50 & 97.85 & 97.39 & 98.54 \\
Dynamic $\uparrow$ & 7.67 & 10.33 & \textbf{24.17} & 21.67 & 11.00 \\
\midrule
RotErr $\downarrow$ & 9.17 & 11.36 & 7.84 & \textbf{5.49} & 6.02 \\
TransErr $\downarrow$ & 17.39 & 12.55 & 9.25 & 8.48 & \textbf{7.62} \\
\midrule
Mat.\ Pix.(K) $\uparrow$ & 201.17 & \textbf{283.23} & 250.03 & 249.14 & 241.12 \\
CLIP-V $\uparrow$ & 92.59 & 93.71 & \textbf{93.91} & 92.36 & 92.59 \\
\bottomrule
\end{tabular}%
}
\end{table}

\begin{table}[t]
\caption{\textbf{Two-view streaming} of one long video (481 frames for \shortname, 489 for MV-Forcing). Latency:
seconds until the first frames of both views are generated. FPS: two-view frame pairs per second once each method's
attention window is full. MV-Forcing's released implementation generates the first view in full before the
second; we run it in the interleaved order of Sec.~3.4 of~\cite{fiebelman2026mv}, built from the released components.}
\label{tab:streaming}
\centering  %
\footnotesize
\begin{tabular}{l cc}
\toprule
Method & Latency (s) $\downarrow$ & FPS $\uparrow$ \\
\midrule
MV-Forcing~\cite{fiebelman2026mv} & 2.56 & 3.0 \\
\midrule
\shortname (ours)                 & \textbf{1.04} & \textbf{7.6} \\
\bottomrule
\end{tabular}
\end{table}

\subsection{Quantitative results}
\label{sec:results:quantitative}

\runin{Text-to-multi-view.}
On MV-Forcing's protocol (\cref{tab:t2mv_fixed}), \shortname follows the requested camera more closely than
MV-Forcing~\cite{fiebelman2026mv} and the bidirectional SynCamMaster~\cite{bai2025syncammaster}, and its two views
agree better on both synchronisation measures. It is also the fastest of the three: its first frames arrive in
under a second, less than half of MV-Forcing's latency (\cref{tab:t2mv_fixed}), and in steady state it streams at 2.5$\times$ MV-Forcing's
frame rate (\cref{tab:streaming}). MV-Forcing generates its view-chunks in turn, decoding,
reconstructing and re-encoding in between; \shortname denoises both views together.
MV-Forcing scores higher on VBench's~\cite{huang2024vbench} Dynamic measure, and narrowly on Aesthetic (56.65
against 56.29); \shortname scores higher than both baselines on Subject Consistency, and higher than SynCamMaster on
Aesthetic and Dynamic.

\runin{Long generation.}
At 161 frames, twice the training window, the bidirectional baselines cannot run, and we compare with
MV-Forcing in its long-video setting (\cref{tab:t2mv_long}). \shortname keeps its lead in camera accuracy
(RotErr / TransErr 5.43 / 7.82 against 7.83 / 17.88) and its lead in speed grows: the full video takes about a third of
the time (20.2\,s against 56.8\,s), because MV-Forcing's cost per chunk keeps rising until its attention window is
full. As at 81 frames, MV-Forcing scores higher on Aesthetic and Dynamic, and \shortname on Subject Consistency.

\runin{Re-angling.}
On 32 held-out static-camera videos, re-angled by the three camera offsets of the text-to-multi-view protocol
(\cref{tab:reangle}), \shortname again has the lowest rotation and translation error, ahead of
our fine-tuned ReCamMaster~\cite{bai2025recammaster}, fine-tuned ReDirector~\cite{park2026redirector} and
FlashRender~\cite{park2026flashrender}, at similar VBench quality and with the highest Imaging score. It also has the shortest total processing time;
FlashRender comes second but, being bidirectional, must receive the whole clip before it produces a frame.
Our teacher is itself fine-tuned from ReCamMaster, so it is unsurprising that it performs similarly to the
ReCamMaster variant fine-tuned for this comparison.

\runin{Ablation.}
\cref{tab:ablation} ablates the key components of \shortname.
\subrunin{Short-clip preparation.} With the same DMD recipe and number of steps, adding short clips~(\cref{sec:appendix:teacher}) to both teacher
training and causal initialisation lowers the student's rotation and translation errors. This comparison evaluates
the combined preparation, not either stage alone.
We hypothesise that short clips help because the causal student generates its first chunk with no earlier frames to condition
on, and every later chunk attends to it through the sink, so the camera placed in the first chunk carries through the
rollout. Clips of one to three chunks train both models to place the requested camera from little temporal context,
which full 81-frame clips do not. This is consistent with the first-frame GRPO reward, which improves pose over
the whole video.
\subrunin{First-frame reward.} GRPO lowers the errors further, although its reward scores only the first frame.
The DMD student already has
lower aggregate errors than its teacher
(\cref{sec:appendix:teacher_student}); the reward lowers them further.
\subrunin{Frame-quality DMD.} The final DMD stage (\cref{sec:method:fq_dmd}) raises the Aesthetic score from 54.35 to
56.29 and Subject Consistency from 97.39 to 98.54, and lowers TransErr from 8.48 to 7.62, while RotErr rises
slightly, from 5.49 to 6.02, still well below the DMD student's 7.84. However, we note that the Dynamic score falls from 21.67
to 11.00, closer to the bidirectional teacher's 7.67, as additional DMD iterations bring the student's output distribution closer
to the teacher's. \Cref{tab:extra_dmd} in the appendix shows the same pattern on long generation and
re-angling.

\subsection{Qualitative results}
\label{sec:results:qualitative}

We strongly encourage viewing the videos on our project page\footnote{\url{https://ebartrum.github.io/syncstream}} to assess visual quality.

\runin{Text-to-2-view video.}
\cref{fig:qual_t2mv_mvf} compares \shortname text-to-2-view generations,
with MV-Forcing outputs on the same prompts and requested poses.
Both models generate realistic video frames
with consistent content across the 2 views;
note that across the evaluation (\cref{tab:t2mv_fixed}), \shortname has lower camera errors than MV-Forcing,
while
generating the output faster (9.5\,s for
ours vs 17.8\,s for theirs).
\Cref{fig:qual_long} shows 30\,s streams from both methods, for an azimuth and an elevation camera request; note that
MV-Forcing's two views show inconsistent content, whereas \shortname's stay consistent (\cref{sec:appendix:long}).

\runin{Video re-angling.}
\cref{fig:qual_reangle} shows the re-angling methods on two held-out real videos, each frame
labelled with its estimated rotation from the input.
At the displayed frames, \shortname and the fine-tuned
ReCamMaster and ReDirector stay within a few degrees of the request;
FlashRender, the only model with comparable speed to ours,
rotates less, most visibly in elevation.
Note that on the bottom two rows, the red block
behind the person's hand and the face of
the dial seem to change appearance
in the FlashRender generated target view, 
whereas our model generates these appearance
details consistently with the source view.
\runin{Frame-quality DMD.}\Cref{fig:qual_extra_dmd} in the appendix shows frames before and
after the frame-quality DMD stage: note that they become sharper and higher in contrast whilst the two views keep
the requested relative pose.

\section{Conclusion}
\label{sec:conclusion}

\shortname unifies text-to-two-view generation and causal %
video re-angling in an implicit auto-regressive
model. Corresponding views are processed jointly, without reconstructing the scene at inference. Short-clip
preparation improves the distilled student, a first-frame pose reward reduces its pose errors
(\cref{tab:ablation}), and a final DMD stage
improves frame quality.
The final model has
lower camera errors than MV-Forcing at 2.5$\times$ its steady-state throughput. We have studied two views, fixed
relative cameras and static source cameras; further views, interactive camera control and real-time rates are
natural next steps.

\section*{Acknowledgments}
This work was supported by the Institute of Information \& Communications Technology Planning \& Evaluation (IITP)
grant funded by the Korea government (MSIT) (RS-2025-02304967, AI Star Fellowship (KAIST)), and additionally by a
Lambda AI research grant. We are grateful to Jeongsol Kim and Geon Yeong Park for helpful discussions.

\clearpage
\section*{LLM Usage Statement}
We used Claude (Anthropic) and Codex (OpenAI) to help implement
our experiments and write this paper:
to edit text for wording,
restructure sections and tables, and
to write scripts that draw diagrams and assemble
qualitative figures.
The method, experimental designs and results
are our own. LLM-assisted text and figures
were checked by the authors, who take full responsibility for
the content of the paper.

{
    \small
    \bibliographystyle{ieeenat_fullname}
    \bibliography{main}
}

\twocolumn[{\centering\Large\bfseries Appendix\par\vspace{1.5em}}]
\appendix

\noindent Video results, including comparisons with the baselines, are available on our project page\footnote{\url{https://ebartrum.github.io/syncstream}}.

\startcontents[appendix]
{\small\printcontents[appendix]{}{1}{\setcounter{tocdepth}{2}}}

\section{Additional results}
\label{sec:appendix:results}

\subsection{Text-to-two-view generation, fixed cameras}
\label{sec:appendix:qualitative}

\begin{figure*}[tp]
\begin{center}
\includegraphics[width=\textwidth]{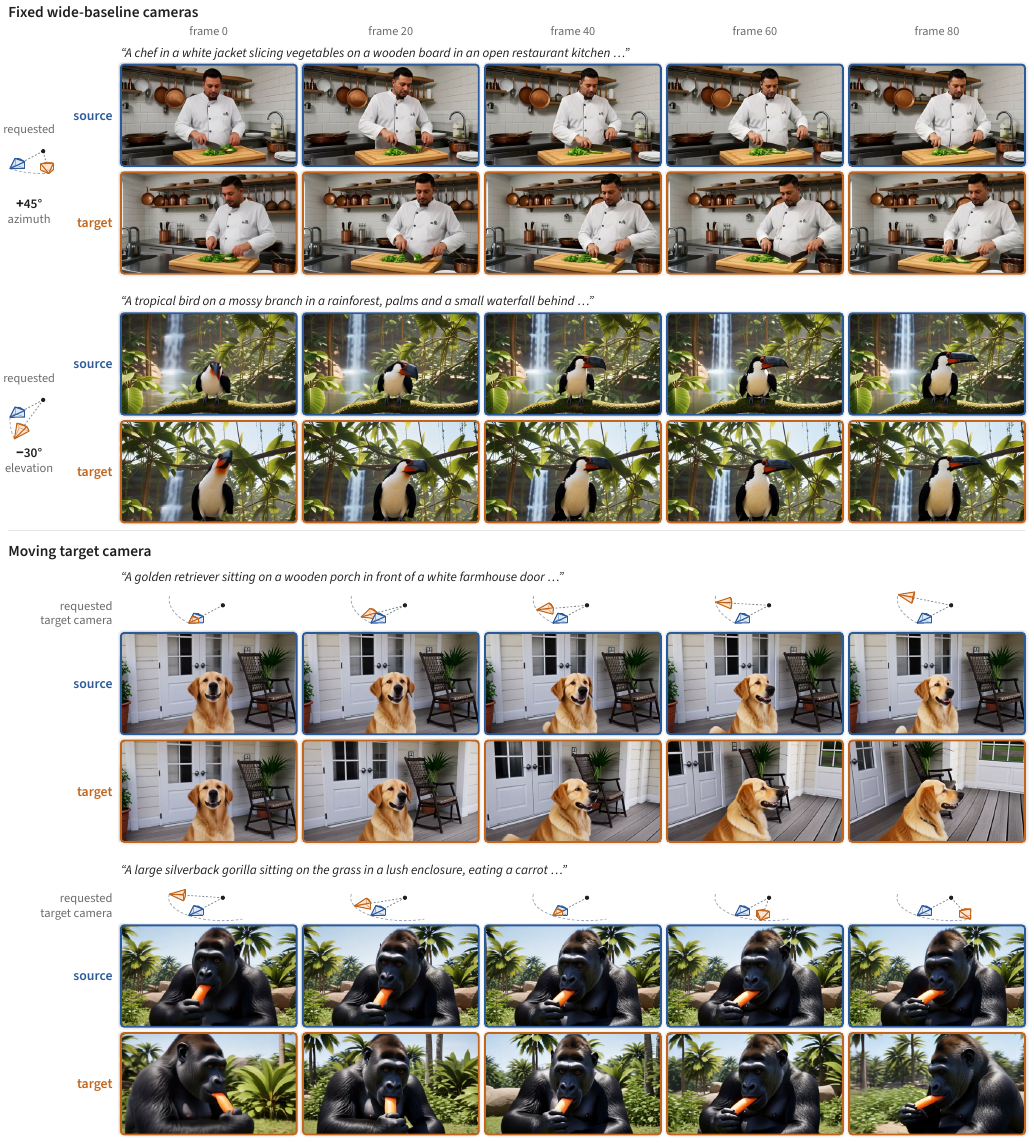}
\end{center}
\caption{Further text-to-multi-view samples of \shortname. Top: fixed cameras at offsets wider than
the evaluation rig's (45$^\circ$ azimuth, 30$^\circ$ elevation). Bottom: a moving target camera that orbits
at constant speed, away from the source (first example) or across it from one side to the other (second),
its requested pose drawn above each frame (seen from above: source \srccam, target \tgtcam). The source
camera is static in every example.}
\label{fig:qualitative_1}
\end{figure*}

\cref{fig:qualitative_1} (top) shows additional text-to-two-view generations from \shortname, generated with wider fixed camera offsets.

\begin{figure*}[tp]
\centering  %
\includegraphics[width=\textwidth]{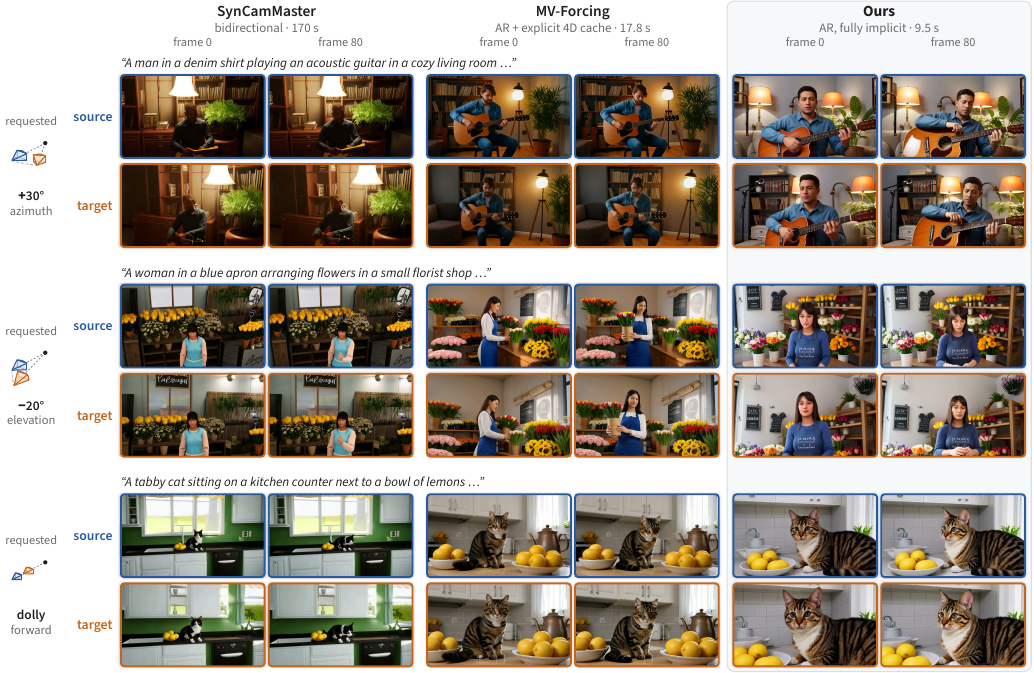}
\caption{Text-to-multi-view video on MV-Forcing's evaluation rig~\cite{fiebelman2026mv}: the same prompt and requested pose for each method, first and last frame of the 81. Left: the requested target camera \tgtcam relative to the source camera \srccam,
seen from above (30$^\circ$ azimuth; a dolly, the target moved forward) and from the side (20$^\circ$
elevation, the target lower and looking up). Times: one 81-frame two-view video, as in \cref{tab:t2mv_fixed}.}
\label{fig:qualitative_2}
\end{figure*}

\cref{fig:qualitative_2} shows a qualitative comparison of \shortname's results
with SynCamMaster and MV-Forcing on cameras sampled from MV-Forcing's evaluation rig.
Note that SynCamMaster renders the guitarist scene dimly,
and changes the visible background behind the cat,
whilst MV-Forcing's dolly target view is close to a copy of its source view.

\begin{figure*}[tp]
\begin{center}
\includegraphics[width=\textwidth]{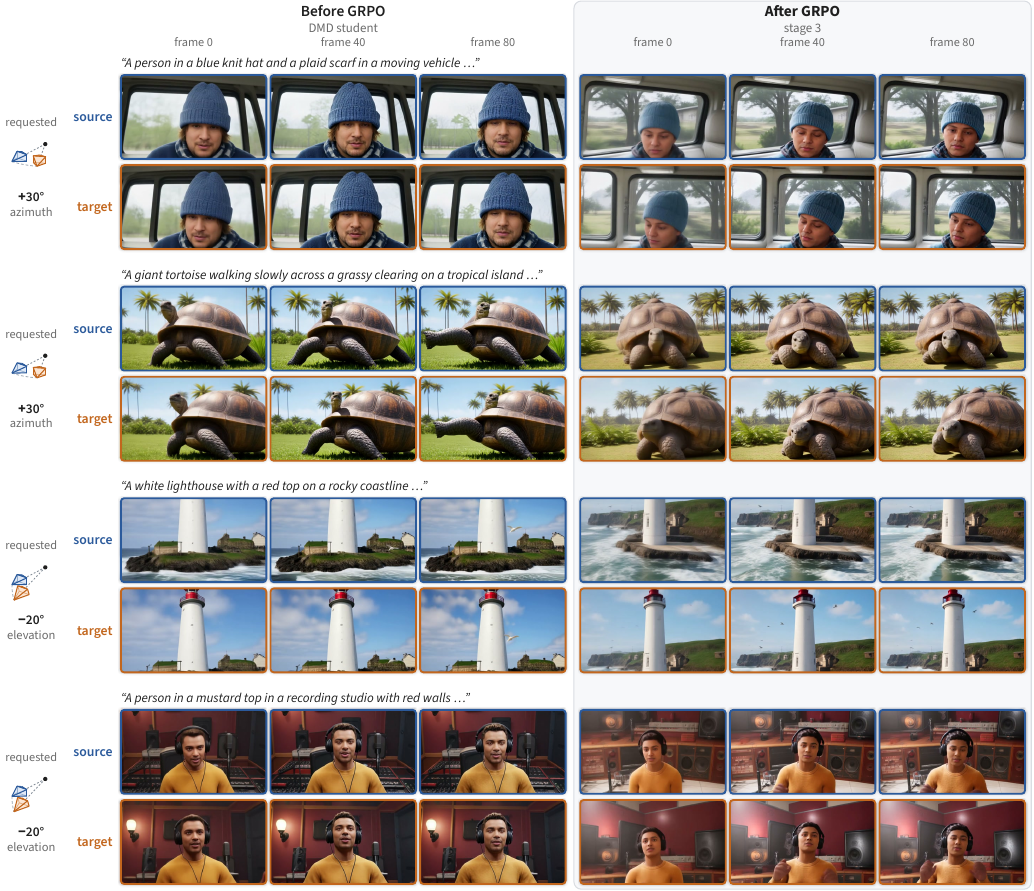}
\end{center}
\caption{Effect of cross-view GRPO (\cref{sec:method:grpo}). The distilled student before GRPO
(``DMD with short-clip FT'' in \cref{tab:ablation}) and after it, for the same prompt,
requested pose and seed, at frames 0, 40 and 80. Before GRPO the target view nearly duplicates the source view
(first and last rows) or falls short of the requested rotation (second and third rows); after it, the two views are
separated by the requested rotation. GRPO also changes the sampled
content, so the two halves show the same request rather than the same scene.}
\label{fig:qual_grpo}
\end{figure*}

\cref{fig:qual_grpo} shows
a visual comparison of results before and after applying
the GRPO stage.
Note that on some prompts the DMD student renders the
target view as a near-copy of the source view,
which the pose reward penalises directly; after GRPO
the target camera turns closer to the requested angle,
corresponding to the drop in RotErr reported in \cref{tab:ablation}.

\subsection{Re-angling comparison with Vista4D and ReCamMaster}
\label{sec:appendix:geometry}

\begin{figure*}[tp]
\centering
\includegraphics[width=\textwidth]{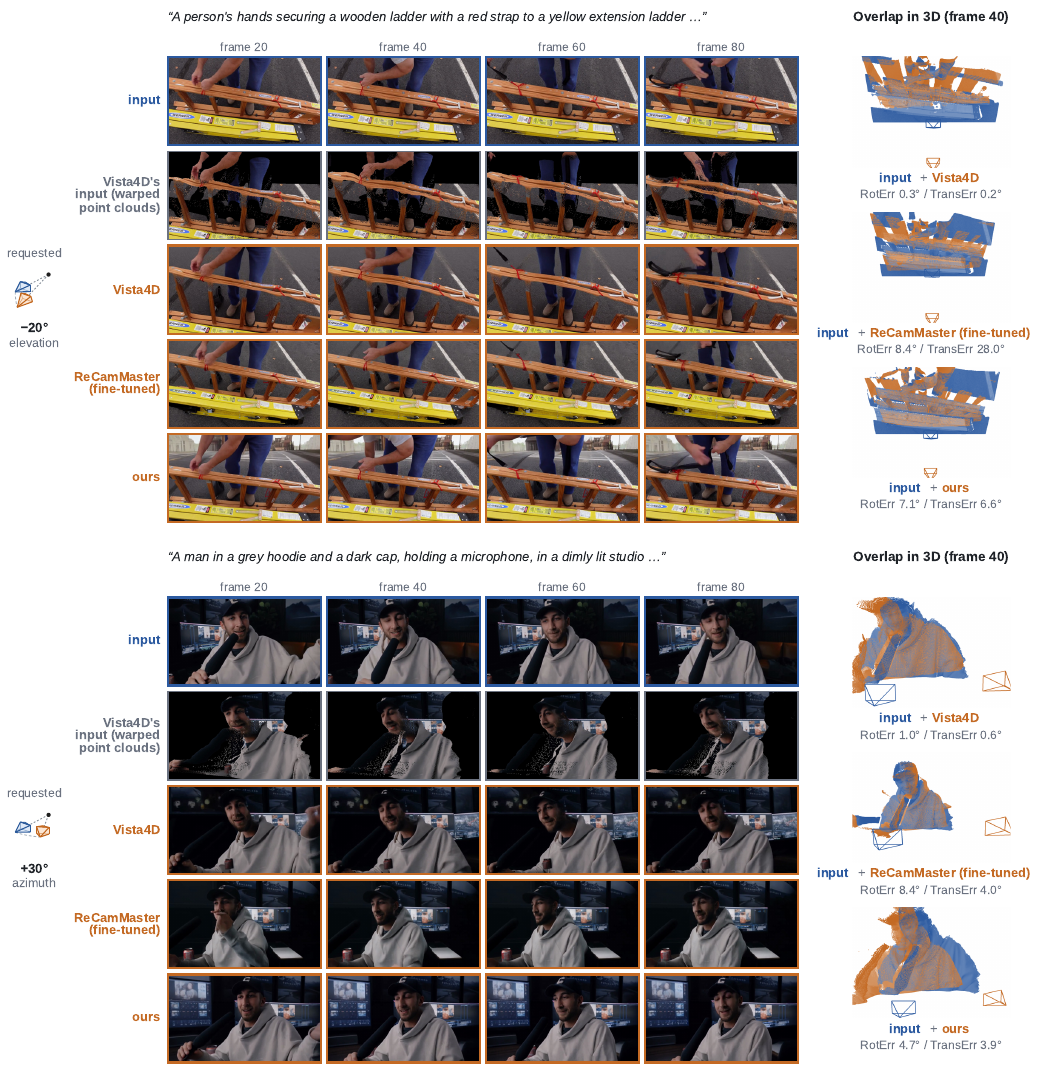}
\caption{
\textbf{Vista4D reaches the requested camera most accurately, but keeps the errors of the point-cloud render that it is conditioned by;
fine-tuned ReCamMaster follows the requested camera less closely than \shortname.}
Two real videos from a static camera (input, blue) are re-angled to a fixed target camera, its requested pose drawn on the left:
20$^\circ$ in elevation (the ladder, top) and 30$^\circ$ in azimuth
(the podcaster, bottom).
Vista4D~\cite{lin2026vista4d} reconstructs the input in 4D, renders the point cloud at the target camera, and completes the render with a 14B bidirectional video model.
Errors of the reconstruction appear in the render and remain in Vista4D's output:
note that the ladder rail stays bent and the podcaster's head stays displaced
forward of the body.
ReCamMaster~\cite{bai2025recammaster} is the fine-tuned model of \cref{tab:reangle}.
As in \cref{tab:reangle} it follows the camera request less accurately than
\shortname and also removes the microphone held by the podcaster in the target view.
Right: we lift the input and each generated view of frame 40 into one 3D space with Depth Anything 3
(DA3)~\cite{lin2025depth}, conditioned on the two requested cameras (drawn as frusta); each point is coloured by the view it comes from.
Under each panel: RotErr / TransErr of that video, measured as in \cref{tab:reangle}. Vista4D's are the lowest because its
input is already a render at the requested camera.}
\label{fig:appendix:geometry_reangle}
\end{figure*}

\cref{fig:appendix:geometry_reangle} shows a comparison of \shortname's
re-angling results with the explicit depth-reprojection method Vista4D~\cite{lin2026vista4d}, 
and the bidirectional implicit method ReCamMaster (fine-tuned as in \cref{tab:reangle}).
We use an 81-frame input video (held-out from our UltraVideo training set) and
show outputs from each model at frames 20, 40, 60 and 80.
On the row above the Vista4D output, we show the depth-warped point cloud which is used
as a conditioning signal for Vista4D. On the right-hand side, we lift the source video
and generated target view to 3D at the requested cameras (at frame 40),
to show how well the two agree in aligned 3D space. Together with the
3D overlap, we additionally show the observed rotation and translation
errors for each model.

Note that Vista4D reaches the requested camera pose most accurately
of the compared models, as its conditioning input
is already rendered at the requested camera.
However,
note that errors in the depth estimation lead to the
wavy boundary artifact in the target view ladder, as
well as causing the podcaster's head to float in front
of his body. These artifacts remain in the Vista4D
output. In contrast, \shortname is fully implicit
and therefore not susceptible to
depth-estimation artifacts.
Note that ReCamMaster under-rotates in both cases,
leading to less accurate camera poses than \shortname.
It also changes the scene for the ``podcaster''
prompt, removing the microphone from the man's
hands in the target view.

\subsection{Long text-to-two-view generation}
\label{sec:appendix:long}

In \cref{tab:t2mv_long}, we evaluate the accuracy of
\shortname and MV-Forcing for 161-frame
text-to-multi-view generation with fixed cameras.
Note that MV-Forcing is the only compared method that generates
multi-view video beyond its training length
(SynCamMaster is limited to 81 frames).
Camera accuracy is averaged over cross-view frame pairs sampled every fourth frame across
the full video. We observe that \shortname maintains
its advantage over MV-Forcing in speed, camera
accuracy, and view synchronisation,
and on Subject Consistency, at the expense of lower Aesthetic and Dynamic scores, a trade-off
discussed in \cref{sec:appendix:limitations}.

\begin{table*}[t]
\caption{\textbf{Long text-to-multi-view generation with fixed cameras: 2 views at 161 frames.
\shortname maintains its lower rotation
and translation error and
generates in about a third of the time.
}
We use MV-Forcing's protocol;
camera metrics are averaged over cross-view frame pairs sampled every fourth frame.
Timings are for the full two-view video on one B200, decoding frames as they are generated; MV-Forcing
is timed in its interleaved order (\cref{tab:streaming}), while its other columns are measured on the output of its
released long-video inference.
Note that MV-Forcing scores higher on Aesthetic and Dynamic; \cref{sec:appendix:limitations} discusses this trade-off.}
\label{tab:t2mv_long}
\begin{center}
\resizebox{\textwidth}{!}{%
\begin{tabular}{l ccc c cc c cc c c}
\toprule
& \multicolumn{3}{c}{Visual Quality} & & \multicolumn{2}{c}{Camera Accuracy} & & \multicolumn{2}{c}{View Synchronisation} & & \\
\cmidrule(lr){2-4} \cmidrule(lr){6-7} \cmidrule(lr){9-10}
Method & Aesthetic $\uparrow$ & Subj.\ Cons.\ $\uparrow$ & Dynamic $\uparrow$ & & RotErr $\downarrow$ & TransErr $\downarrow$ & & Mat.\ Pix.(K) $\uparrow$ & CLIP-V $\uparrow$ & & Time (s) $\downarrow$ \\
\midrule
MV-Forcing~\cite{fiebelman2026mv} & \textbf{57.09} & 97.06 & \textbf{22.67} & & 7.83 & 17.88 & & 229.52 & 91.33 & & 56.8 \\
\midrule
\shortname (ours)                 & 56.43 & \textbf{98.17} & 7.67 & & \textbf{5.43} & \textbf{7.82} & & \textbf{238.77} & \textbf{92.87} & & \textbf{20.2} \\
\bottomrule
\end{tabular}%
}
\end{center}
\end{table*}

\Cref{tab:t2mv_long30} repeats this comparison for 30\,s long generation
(489 frames), on the first 50 of MV-Forcing's test prompts.
\shortname keeps its lower camera error (RotErr / TransErr 5.69 / 8.10 against 8.21 / 16.81) and generates the full
video in 63.1\,s against 162.3\,s. As at 81 and 161 frames, MV-Forcing scores higher on Aesthetic and Dynamic, and
here also slightly higher on matched pixels, while \shortname scores higher on Subject Consistency and CLIP-V.

\begin{table*}[t]
\caption{\textbf{Long text-to-multi-view generation with fixed cameras: 2 views at 30\,s (489 frames).}
\shortname keeps its lower rotation and translation error at three times the length of \cref{tab:t2mv_long}, and
generates the full video in well under half the time. We use MV-Forcing's protocol on the first 50 of its 100 test
prompts; camera metrics are averaged over cross-view frame pairs sampled every fourth frame across the full video.
Timings are for the full two-view video on one B200, as in \cref{tab:t2mv_long}.}
\label{tab:t2mv_long30}
\begin{center}
\resizebox{\textwidth}{!}{%
\begin{tabular}{l ccc c cc c cc c c}
\toprule
& \multicolumn{3}{c}{Visual Quality} & & \multicolumn{2}{c}{Camera Accuracy} & & \multicolumn{2}{c}{View Synchronisation} & & \\
\cmidrule(lr){2-4} \cmidrule(lr){6-7} \cmidrule(lr){9-10}
Method & Aesthetic $\uparrow$ & Subj.\ Cons.\ $\uparrow$ & Dynamic $\uparrow$ & & RotErr $\downarrow$ & TransErr $\downarrow$ & & Mat.\ Pix.(K) $\uparrow$ & CLIP-V $\uparrow$ & & Time (s) $\downarrow$ \\
\midrule
MV-Forcing~\cite{fiebelman2026mv} & \textbf{57.82} & 96.40 & \textbf{23.00} & & 8.21 & 16.81 & & \textbf{229.42} & 90.92 & & 162.3 \\
\midrule
\shortname (ours)                 & 57.39 & \textbf{97.10} & 6.00 & & \textbf{5.69} & \textbf{8.10} & & 226.99 & \textbf{92.90} & & \textbf{63.1} \\
\bottomrule
\end{tabular}%
}
\end{center}
\end{table*}

In \cref{fig:qual_long}, we show qualitative
comparisons of \shortname's results
on long 30\,s two-view video generation with
MV-Forcing, on two text prompts and camera configurations.
\shortname maintains temporal consistency
across the full video duration, despite only
sampling 81-frame videos during training.
Note that for the bakery prompt results,
in MV-Forcing's generated target view,
a second person appears behind the counter,
which is inconsistent with the generated
source view. For the lighthouse prompt, a second
lighthouse appears over time in MV-Forcing's source view but not in its target view, and its target view tilts less
than requested. In both examples, \shortname's results
are view-consistent.

\subsection{Long video re-angling}
\label{sec:appendix:long_reangle}

\begin{figure*}[tp]
\centering
\includegraphics[width=\textwidth]{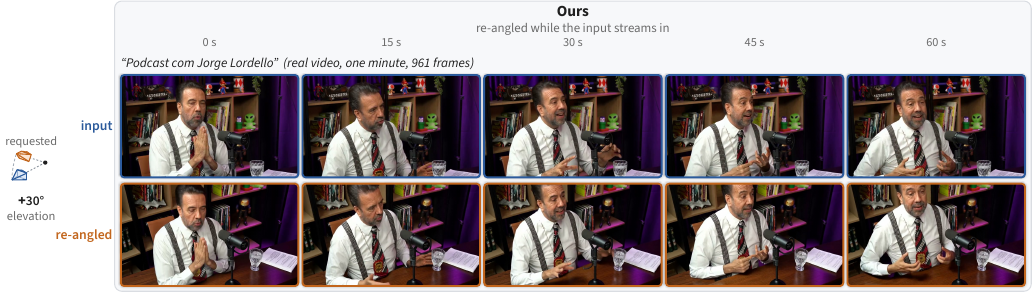}
\caption{Re-angling a one-minute long video (961 frames) to a fixed target camera (source: ``Podcast com
Jorge Lordello'', Wikimedia Commons, CC BY 3.0). We re-angle to a target camera 30$^\circ$ above the source camera,
looking down at the scene, reading the input chunk by chunk as it streams in. Although the source video is almost twelve
times longer than the 81-frame training window, the re-angled view remains stable and consistent, with no drift in
camera pose or appearance over its full duration, whilst the speaker's gestures follow the source.}
\label{fig:qual_long_reangle}
\end{figure*}

In \cref{fig:qual_long_reangle}, we show results for re-angling a one-minute long real video (961 frames, almost
twelve times the 81-frame training window) to a camera 30$^\circ$ above the source camera, reading the input as it is
streamed in chunkwise. Notably, over the whole minute, the re-angled view holds its fixed camera pose and maintains
temporal consistency, whilst following the speaker's motion in the source video.

\begin{figure*}[t]
\centering
\includegraphics[width=\textwidth]{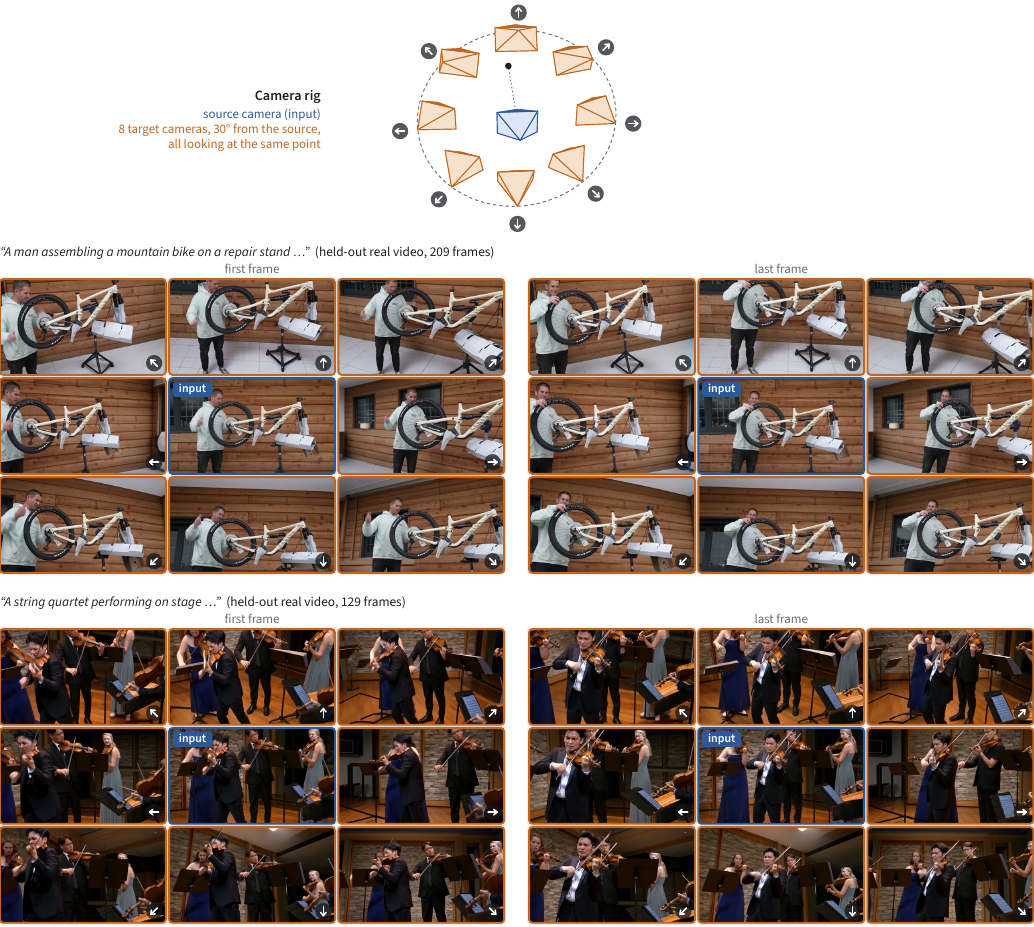}
\caption{Long video re-angling to a rig of eight fixed cameras. We show re-angling results for eight target
cameras positioned on a 30$^\circ$ cone around the source camera, each view generated separately while the input
streams in chunkwise. Top: the camera rig, the source camera (blue) and the eight target cameras (orange), all looking
at the same point. Each grid shows the input view (centre) and the eight re-angled views, each placed in the position
that its camera moved to (see arrows). We show the first and the last frame per view, for two held-out real videos
(209 and 129 frames respectively). Full videos are available on the project page\footref{fn:projectpage_a4}.}
\label{fig:qual_cone_reangle}
\end{figure*}

In \cref{fig:qual_cone_reangle}, we re-angle two held-out real videos over their full length (209 and 129
frames) to a rig of eight fixed target cameras, placed on a 30$^\circ$ cone around the source camera: up, down, left,
right and the four diagonals. Each view follows the subjects' motion in the input and holds its fixed camera pose over
its full duration. Note that \shortname re-angles to one target camera at a time, so the eight target views are
generated separately, each conditioned only on the source video. Regions that are unseen in the source video are therefore generated independently per view and can
differ between them, e.g., the windows behind the mountain bike. Generating further views jointly, so that
they are also mutually consistent, is left for
future work (\cref{sec:appendix:limitations}). The full videos, including the one-minute video re-angled to all eight
cameras, can be seen on our project page\footnote{\url{https://ebartrum.github.io/syncstream}\label{fn:projectpage_a4}}.

\subsection{Moving target cameras (preliminary results)}
\label{sec:appendix:moving}

\begin{figure*}[tp]
\centering
\includegraphics[width=\textwidth]{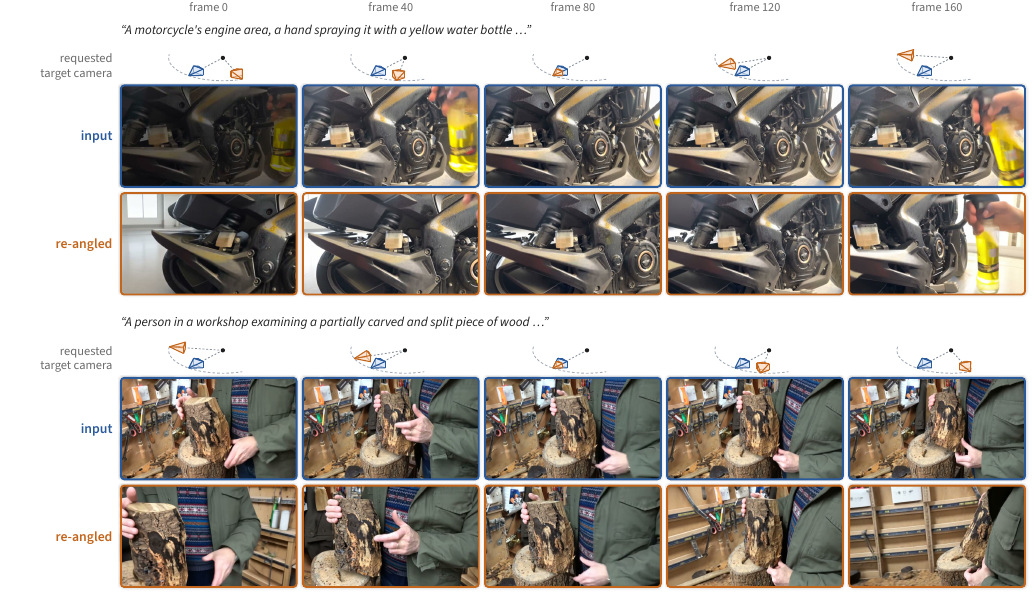}
\caption{Video re-angling with a moving target camera (preliminary).
\shortname re-renders two held-out real
videos (161 frames) with static cameras while the
target camera orbits the subject at constant angular velocity,
from $60^\circ$ on one side of the source camera to
$60^\circ$ on the other (top: left to right; bottom: right to left).
The requested target camera is drawn above each
frame (seen from above: source \srccam, target \tgtcam).}
\label{fig:qual_reangle_moving}
\end{figure*}

\shortname is conditioned on one relative pose per latent frame;
	this condition can in principle
	be varied over time.
	We show preliminary qualitative results
	generated with this setting.
	The bottom half of \cref{fig:qualitative_1}
shows two examples, generated
as 81-frame text-to-two-view videos.
In the first, the target
camera starts at the source pose and orbits the subject at a constant rotation velocity per frame,
reaching $59^\circ$ in azimuth and $9^\circ$ in
elevation at frame 80. In the second, the target camera
sweeps across the source camera from $+60^\circ$ to $-60^\circ$ in azimuth over
the 81 frames.
The same also applies to re-angling:
in \cref{fig:qual_reangle_moving} we show re-angling
results for two held-out real videos
while the target camera orbits the subject through $120^\circ$ of azimuth, over 161 frames.
Note that \shortname reads the input source video chunk by chunk,
and receives each chunk's requested camera condition
as it is generated.
These results are limited to constant-speed orbits; trajectories that start, stop, turn or change speed are left
for future work (\cref{sec:appendix:limitations}).
We measure how closely \shortname follows such sweeps in \cref{sec:appendix:limitations}.

\section{Analysis}
\label{sec:appendix:analysis}

\subsection{Camera accuracy in detail}
\label{sec:appendix:camera_detail}

\begin{table*}[t]
\caption{Camera accuracy per configuration of the evaluation rig: 30$^\circ$ azimuth, 20$^\circ$ elevation
and a pure dolly (0$^\circ$ rotation), as RotErr / TransErr. Top: text-to-multi-view video with fixed
cameras (\cref{tab:t2mv_fixed}, 100 prompts, 81 frames). Bottom: re-angling of 32 held-out videos
(\cref{tab:reangle}). The reward of \cref{sec:method:grpo} lowers the rotation error at the rotated
configurations, azimuth and elevation, and raises it slightly on the dolly, where no rotation is requested.
}
\label{tab:per_camera}
\begin{center}
\small
\begin{tabular}{l c cc c cc c cc}
\toprule
& & \multicolumn{2}{c}{30$^\circ$ azimuth} & & \multicolumn{2}{c}{20$^\circ$ elevation} & & \multicolumn{2}{c}{dolly} \\
\cmidrule(lr){3-4} \cmidrule(lr){6-7} \cmidrule(lr){9-10}
Method & & RotErr & TransErr & & RotErr & TransErr & & RotErr & TransErr \\
\midrule
\multicolumn{10}{l}{\emph{Text-to-multi-view video, fixed cameras}} \\
SynCamMaster~\cite{bai2025syncammaster}      & & 10.87 & 18.80 & & 8.23 & 28.81 & & 3.24 & 13.58 \\
MV-Forcing~\cite{fiebelman2026mv}            & & 10.32 & 12.47 & & 9.32 & 19.23 & & 2.66 & 14.46 \\
\shortname teacher (bidir., 50 steps)        & & 13.84 & 17.93 & & 10.93 & 23.95 & & 2.75 & 10.30 \\
DMD student (before GRPO)                    & & 14.07 & 8.58 & & 8.11 & 12.01 & & \textbf{1.33} & 7.15 \\
+ GRPO                            & & \textbf{8.93} & \textbf{6.99} & & \textbf{5.70} & 12.93 & & 1.85 & 5.51 \\
+ Frame quality DMD (ours final)                 & & 10.42 & 7.18 & & 6.27 & \textbf{10.85} & & 1.37 & \textbf{4.84} \\
\midrule
\multicolumn{10}{l}{\emph{Video re-angling}} \\
ReCamMaster (fine-tuned)~\cite{bai2025recammaster} & & 11.72 & 18.65 & & 10.70 & 31.59 & & 5.37 & 18.62 \\
ReDirector (fine-tuned)~\cite{park2026redirector} & & 15.34 & 17.56 & & 14.51 & 33.53 & & 4.71 & 13.06 \\
FlashRender~\cite{park2026flashrender}       & & 12.98 & 16.83 & & 11.61 & 25.31 & & 3.78 & 14.09 \\
\shortname teacher (bidir., 50 steps)        & & 12.21 & 16.94 & & 9.10 & 30.38 & & 5.64 & 16.99 \\
+ GRPO                            & & \textbf{8.02} & 10.63 & & \textbf{6.29} & 19.87 & & \textbf{2.10} & 11.04 \\
+ Frame quality DMD (ours final)                 & & 8.53 & \textbf{9.83} & & 7.12 & \textbf{19.28} & & 2.51 & \textbf{8.55} \\
\bottomrule
\end{tabular}
\end{center}
\end{table*}

In \cref{tab:per_camera}, we provide the camera errors
of \cref{tab:t2mv_fixed,tab:reangle}, separated by configuration.
We observe that the cross-view reward helps where a rotation is requested;
before and after applying GRPO, RotErr falls
from 14.07 to 8.93 at 30$^\circ$ azimuth and from 8.11 to 5.70 at 20$^\circ$ elevation
(it also rises from 1.33 to
1.85 on the dolly, where no rotation is requested).
The frame-quality stage gives back part of this gain where a rotation is requested (RotErr 10.42 at
30$^\circ$ azimuth and 6.27 at 20$^\circ$ elevation), lowers it on the dolly (1.37), and lowers TransErr in
elevation and on the dolly.

\begin{table}[t]
\caption{\textbf{Reward design on the full protocol} of \cref{tab:t2mv_fixed} (100 prompts, 81 frames), at
step 1000 of GRPO from the same DMD student. Scoring the pose at frames 0, 4 and 8 of the first chunk also lowers
the rotation error, but less than scoring frame 0 alone.}
\label{tab:reward_ablation_full}
\centering
\footnotesize
\setlength{\tabcolsep}{3pt}
\begin{tabular}{@{}lccc@{}}
\toprule
Metric & DMD & \begin{tabular}[b]{@{}c@{}}+ GRPO\\frames 0, 4, 8\end{tabular} & \begin{tabular}[b]{@{}c@{}}+ GRPO\\frame 0 (ours)\end{tabular} \\
\midrule
Aesthetic $\uparrow$ & 54.78 & \textbf{55.93} & 54.35 \\
Subj.\ Cons.\ $\uparrow$ & \textbf{97.85} & 97.32 & 97.39 \\
Dynamic $\uparrow$ & \textbf{24.17} & 22.83 & 21.67 \\
\midrule
RotErr $\downarrow$ & 7.84 & 6.45 & \textbf{5.49} \\
TransErr $\downarrow$ & 9.25 & 8.70 & \textbf{8.48} \\
\midrule
Mat.\ Pix.(K) $\uparrow$ & 250.03 & \textbf{265.13} & 249.14 \\
CLIP-V $\uparrow$ & \textbf{93.91} & 93.10 & 92.36 \\
\bottomrule
\end{tabular}
\end{table}

In \cref{tab:reward_ablation_full},
we test the effect of computing the cross-view reward on different frames.
We adopt the full protocol of \cref{tab:t2mv_fixed},
and evaluate after 1000 GRPO steps per variant.
We find that scoring frames 0, 4 and 8 does indeed
lower the rotation error of the DMD student (7.84 to 6.45), but
less than scoring frame 0 alone (5.49).
Nevertheless, it keeps slightly more of the student's visual quality
(Aesthetic 55.93, Dynamic 22.83, against 54.35 and 21.67).

\subsection{Pose errors of the DMD student and its teacher}
\label{sec:appendix:teacher_student}

\begin{figure}[t]
\centering
\includegraphics[width=\columnwidth]{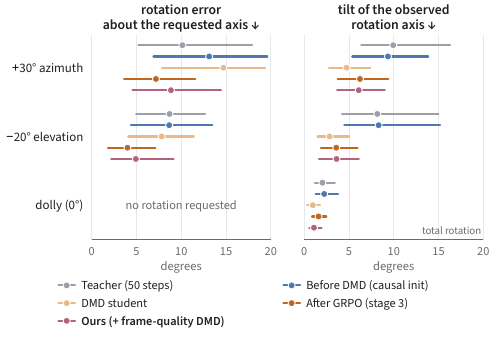}
\caption{Rotation estimated by the pose judge of \cref{tab:t2mv_fixed}, as its rotation error about the requested axis
(left) and the tilt of the observed rotation axis away from the requested one (right; for the dolly, which
requests no rotation, the total rotation), lower being better in both, for the teacher, the causal initialisation,
the DMD student, the student after applying GRPO, and the final model: median (dot) and interquartile range (bar) over the 2,100 frame pairs of
each configuration (100 prompts, every fourth frame out of 81 total frames).}
\label{fig:teacher_student_pose}
\end{figure}

\begin{figure*}[tp]
\begin{center}
\includegraphics[width=\textwidth]{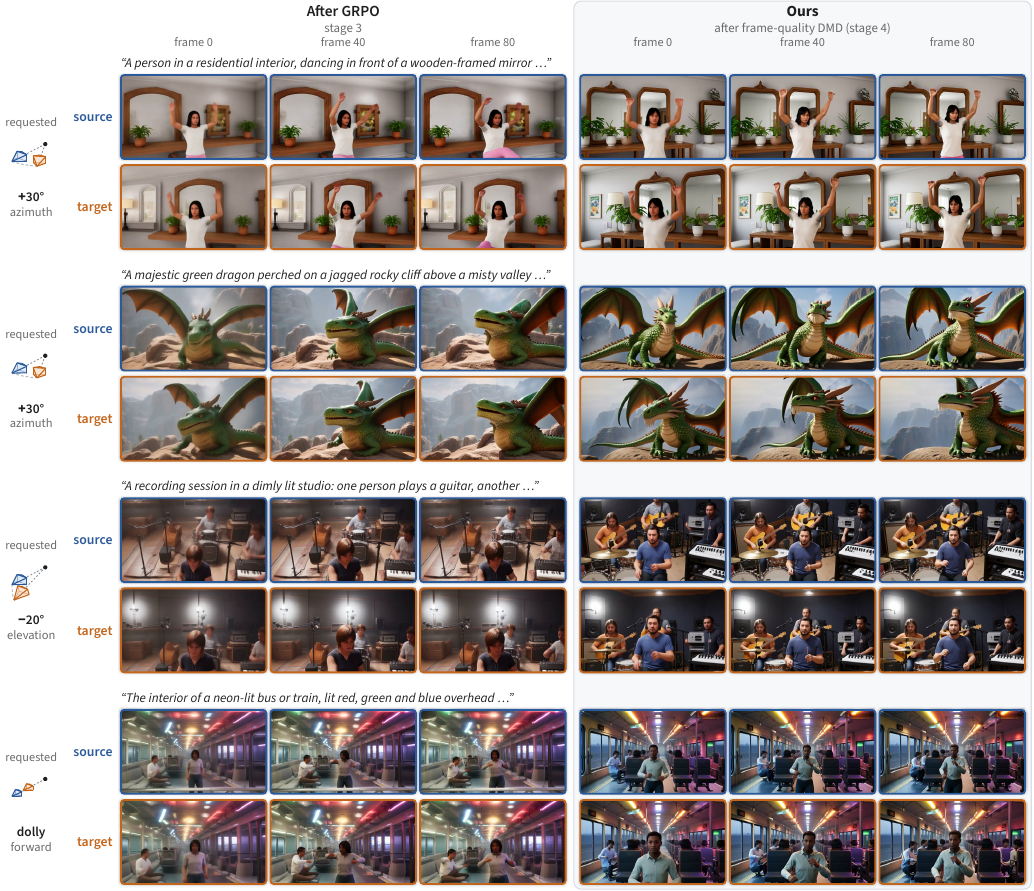}
\end{center}
\caption{Effect of the frame-quality DMD stage (\cref{sec:method:fq_dmd}). We
	show \shortname outputs before and after 2000 further DMD steps, for the
	same prompt, requested pose and seed, at frames 0, 40 and 80. After the
	GRPO stage (left), output frames are often hazy or washed out. The
	additional frame-quality DMD steps applied to our final model (right)
	make outputs sharper and higher in contrast,
	while the two
	views keep the requested relative pose.}
\label{fig:qual_extra_dmd}
\end{figure*}

\begin{table*}[t]
\centering
\caption{\textbf{Effect of the frame-quality DMD stage.} Evaluating the student after GRPO (stage 3) and after
additional frame-quality DMD steps (stage 4). Text-to-multi-view: 100 heldout test prompts (reduced to 50 for the 30\,s generation); re-angling:
the 32 held-out clips of \cref{tab:reangle}.}
\label{tab:extra_dmd}
\small
\setlength{\tabcolsep}{3.5pt}
\begin{tabular}{lcccccccc}
\toprule
& \multicolumn{4}{c}{Visual Quality} & \multicolumn{2}{c}{Camera Accuracy} & \multicolumn{2}{c}{View Synchronisation} \\
\cmidrule(lr){2-5} \cmidrule(lr){6-7} \cmidrule(lr){8-9}
Method & Aesthetic $\uparrow$ & Imaging $\uparrow$ & Subj.\ Cons.\ $\uparrow$ & Dynamic $\uparrow$
  & RotErr $\downarrow$ & TransErr $\downarrow$ & Mat.\ Pix.(K) $\uparrow$ & CLIP-V $\uparrow$ \\
\midrule
\multicolumn{9}{l}{\emph{Text-to-multi-view video, 81 frames}} \\
After GRPO & 54.35 & -- & 97.39 & \textbf{21.67} & \textbf{5.49} & 8.48 & \textbf{249.14} & 92.36 \\
\shortname (ours) & \textbf{56.29} & -- & \textbf{98.54} & 11.00 & 6.02 & \textbf{7.62} & 241.12 & \textbf{92.59} \\
\midrule
\multicolumn{9}{l}{\emph{Long generation, 161 frames}} \\
After GRPO & 53.94 & -- & 96.82 & \textbf{17.83} & 5.47 & 9.12 & \textbf{246.12} & 92.45 \\
\shortname (ours) & \textbf{56.43} & -- & \textbf{98.17} & 7.67 & \textbf{5.43} & \textbf{7.82} & 238.77 & \textbf{92.87} \\
\midrule
\multicolumn{9}{l}{\emph{Long generation, 30\,s (489 frames)}} \\
After GRPO & 54.66 & -- & 94.77 & \textbf{22.33} & 6.08 & 9.84 & 225.38 & 91.36 \\
\shortname (ours) & \textbf{57.39} & -- & \textbf{97.10} & 6.00 & \textbf{5.69} & \textbf{8.10} & \textbf{226.99} & \textbf{92.90} \\
\midrule
\multicolumn{9}{l}{\emph{Video re-angling}} \\
After GRPO & 50.28 & 64.77 & 94.35 & -- & \textbf{5.47} & 13.85 & 231.69 & 88.20 \\
\shortname (ours) & \textbf{51.53} & \textbf{66.22} & \textbf{94.76} & -- & 6.05 & \textbf{12.55} & \textbf{243.63} & \textbf{88.80} \\
\bottomrule
\end{tabular}
\end{table*}

In \cref{tab:ablation} the DMD student surprisingly has lower RotErr and TransErr than the bidirectional
teacher it is distilled from. To investigate this, we decompose the rotation error of each model variant into two
parts: the error of its rotation about the requested axis, and the tilt of the observed rotation axis away from the
requested one (\cref{fig:teacher_student_pose}). We find that the student's
rotation about the requested axis is not more accurate than the teacher's (\cref{fig:teacher_student_pose}, left);
however, its observed rotation axis is closer to the requested one (\cref{fig:teacher_student_pose}, right), with a median tilt of 4.7$^\circ$ against 9.9$^\circ$ under azimuth and
2.8$^\circ$ against 8.2$^\circ$ under elevation. The teacher's larger tilt comes from rotation that was not requested,
such as roll under an azimuth request, and DMD reduces both the spread of this rotation and a consistent bias in it: under an azimuth request the teacher rolls by 2.6$^\circ$ on average, and the student by 0.1$^\circ$. The causal
initialisation that DMD starts from (\cref{sec:method:student}) still rolls like the teacher (2.1$^\circ$), so both
changes appear during distillation. The smaller spread, visible in the narrower bars of
\cref{fig:teacher_student_pose} (right), is consistent with DMD's mode-seeking objective, which
favours the teacher's most typical outputs over its full spread. The removed bias is likely due to the camera trajectories sampled during
distillation. The
teacher and the causal initialisation learn from the dataset camera paths, including ones that roll, whereas
data-free DMD samples only orbit cameras, which never roll (\cref{sec:appendix:dmd_trajectories}). The DMD objective
also changes at the same stage, so we cannot separate the two.

The student's TransErr is lower because the baseline direction between its two views is closer to the
requested one: its camera centre lies on the orbit implied by its own rotation (within a median of 4$^\circ$, against 13$^\circ$ for the teacher under azimuth), whereas the
teacher's often does not, as if its target camera were translated without a
fixed look-at point. This is also likely
due to the orbit-only cameras of data-free DMD, in which the target camera always looks at a fixed point (\cref{sec:appendix:dmd_trajectories}).

The GRPO stage then corrects the student's rotation about the requested axis
(\cref{fig:teacher_student_pose}, left): its camera turns further, and the median rotation error about that axis
falls from 14.7$^\circ$ to 7.2$^\circ$ under azimuth and from 7.8$^\circ$ to 4.0$^\circ$ under elevation, while the tilt stays
well below the teacher's (6.2$^\circ$ and 3.6$^\circ$; \cref{fig:teacher_student_pose}, right). The final frame-quality DMD stage partly reverts this
correction (8.8$^\circ$ and 4.9$^\circ$) but keeps the same tilt (6.1$^\circ$ and 3.6$^\circ$), so both stay below the teacher's
(10.1$^\circ$ and 8.7$^\circ$ for the rotation error, 9.9$^\circ$ and 8.2$^\circ$ for the tilt).

\subsection{Streaming speed}
\label{sec:appendix:streaming}

\cref{tab:streaming} of the main paper reports the steady-state streaming rate and first-frame latency of \shortname
and MV-Forcing. Both rates stayed constant from the point where the attention window is full to the end of the run.
Our interleaved run of MV-Forcing is built from its released components: on three 81-frame videos its output is
identical to that of the released implementation, and on longer videos it differs in how the confidence mask is
normalised.

The cost of generating one 12-frame two-view chunk is not constant at the start of a stream: it
grows with the attention context until each method's window is full. \shortname's window (12 latent
frames) is full from the fifth chunk, after which a chunk takes 1.59\,s. MV-Forcing's window (21 latent
frames) is full only from the eighth block, beyond the 81 frames of \cref{tab:t2mv_fixed}: its 81-frame
video averages 2.54\,s per block (17.8\,s for 7 blocks), whereas its 161-frame video averages 4.06\,s
(56.8\,s for 14 blocks); over the 489-frame run of \cref{tab:streaming} it averages 3.96\,s per block, and
its steady state is 4.03\,s. This is why our
time advantage grows from 47\% less time at 81 frames to 64\% at 161 frames, and approaches the
2.5-fold difference of \cref{tab:streaming} in long streams.

\subsection{Limitations}
\label{sec:appendix:limitations}

\paragraph{Visual quality.} The cross-view GRPO stage trades a small amount of visual quality
for camera accuracy: from the distilled student to the student after GRPO (\cref{tab:ablation}), RotErr falls from 7.84
to 5.49 and TransErr from 9.25 to 8.48, while Aesthetic falls from 54.78 to 54.35, Subject Consistency from 97.85 to
97.39 and Dynamic from 24.17 to 21.67. The reward scores only the relative pose of the two views, and the KL penalty
that keeps the policy close to the distilled student (\cref{sec:appendix:grpo}) limits, but does not prevent, this
drift. Where the reward is computed moves the balance: scoring frames 0, 4 and 8 keeps more of the student's quality
(Aesthetic 55.93, Dynamic 22.83) but lowers RotErr less (6.45; \cref{tab:reward_ablation_full}).
The frame-quality stage (\cref{sec:method:fq_dmd}) more than recovers Aesthetic and Subject Consistency (56.29
and 98.54) while keeping most of the camera gain (RotErr 6.02), but at the cost of motion: Dynamic falls from 21.67 to
11.00, well below MV-Forcing's 26.17, and MV-Forcing still scores slightly higher on Aesthetic (56.65). No single
checkpoint of ours is therefore best on camera accuracy, frame quality and motion at once; a reward that also scores
visual quality and motion may reduce this trade-off.

\paragraph{Moving target cameras.} We measure camera following on 10 of MV-Forcing's prompts with three
trajectories each, in which the target camera sweeps in a straight azimuth--elevation direction at a constant
$0.75^\circ$ per frame over all 81 frames. \shortname follows about half of the requested motion: the median slope of the achieved against the
requested pose change since the first frame is 0.50, against 0.83 for its bidirectional teacher, with RotErr 14.43
against 11.92. GRPO, whose reward scores the first frame only, leaves this slope unchanged (0.55 before it and 0.54
after), and the frame-quality stage lowers it slightly, to 0.50.
Following arbitrary camera trajectories, including ones that start, stop or turn within the clip, is left for future
work.

\paragraph{Real-time rate.} At the model's native 16 frames per second, our steady-state rate of 7.6 two-view
frame pairs per second on one B200 (\cref{tab:streaming}) is 47\% of real time; full real-time generation
remains for future work.

\paragraph{Number of views and source camera.} \shortname works with exactly two views: in text-to-two-view
generation it generates both, and in re-angling it generates the target view from the given source view. Every stage
is trained on view pairs, and the two views occupy fixed RoPE temporal positions ($j$ and $j + 21$,
\cref{sec:method:student}), so adding further cameras would require a new layout and retraining. Re-angling
to several target cameras is therefore done one camera at a time, each target view conditioned only on the source
video, so regions unseen in the source video can differ between the target views (\cref{fig:qual_cone_reangle}).
MV-Forcing extends to further views by generating them one after another; all our comparisons are at two views. Extending \shortname to generate more than two mutually
consistent views, whilst retaining its fast generation speed, is left for future work. %
Camera motion enters only through the target camera's pose relative to the source camera, and the source
camera itself is static in almost all of our training data (\cref{sec:appendix:dataset_details}) and in every
evaluation. Re-angling footage whose own camera moves, such as
handheld video, is therefore not currently supported.

\section{Training and evaluation details}
\label{sec:appendix:details}

\subsection{Dataset details}
\label{sec:appendix:dataset_details}

Every training stage samples from five datasets, with probabilities SynCamVideo 0.35, UltraVideo 0.2,
DL3DV-10K 0.15, MultiCamVideo 0.15 and Syn4D 0.15. All samples are 81 frames at $832\times480$ per view, and every
camera reaches the model in one convention and with one lens, SynCamVideo's $52.67^\circ$ horizontal field of view.

\paragraph{SynCamVideo}~\cite{bai2025syncammaster}: 3{,}400 synthetic dynamic scenes, each rendered by ten static
cameras; a sample is a pair of them.

\paragraph{DL3DV-10K}~\cite{ling2023dl3dv}: multi-view stills of 842 static scenes, ten views each, cropped to our
lens and posed in metric scale. A sample is one of 8{,}300 co-visible view pairs (relative rotation $6.7^\circ$ to
$28.9^\circ$, median $13.9^\circ$), each still repeated along the frame axis.

\paragraph{UltraVideo}~\cite{xue2025ultravideo}: 3{,}741 real, high-quality single-view clips with static cameras,
selected by filtering captions for the phrase ``static camera throughout''. We synthesise the second view with a
homography. A rotation $\rmR$ of the camera about its centre maps the image by $\rmK\rmR\rmK^{-1}$ for any scene,
since it causes no parallax, so the warped clip is an exact second view with the relative pose $[\rmR \mid \mathbf{0}]$.
The source view is a centre crop of the clip zoomed by 1.35, so that the rotated target view stays inside the frame and
has no holes. Half of the targets hold one rotation for the whole clip (median $4.7^\circ$, at most $9.6^\circ$); the
other half sweep from one rotation to another (start median $4.8^\circ$, travel median $6.7^\circ$, at most
$18.2^\circ$), so that not every trajectory starts at the source camera.

\paragraph{MultiCamVideo}~\cite{bai2025recammaster}: ReCamMaster's synthetic training set, ten synchronised cameras per
scene that all start at the same pose. We use the scenes rendered with SynCamVideo's lens, take each scene's static
camera as the source view and three of its moving cameras as targets, and drop pans (cameras whose centre travels less
than 1\,cm), which turn away from the content the caption describes: 7{,}948 pairs over 3{,}397 scenes. A pair is
played in reverse with probability 0.5, so that its target camera ends at the source camera rather than starting there.

\paragraph{Syn4D}~\cite{jiang2026syn4d}: synthetic dynamic scenes filmed by moving cameras. We take 81-frame windows
of camera pairs whose mean relative rotation is at least $15^\circ$, balanced over $15^\circ$ bins of that rotation and
over its 29 scenes (1{,}160 pairs over 1{,}048 windows), and crop every view to our lens.

\paragraph{Captions.} All five datasets are recaptioned with Qwen2.5-VL-7B-Instruct~\cite{qwen2.5-VL} in a
consistent style (about 100 words), one caption per source view, so that the length and style of a
caption do not reveal its dataset, and with it the camera regime. The captions describe the content only, and end, as
every evaluation prompt does, with ``Static camera, fixed viewpoint.''; for Syn4D this sentence is added only when the
source camera is static over the window.

\paragraph{Source camera.} The source view is static or near-static in all training data. The exception is Syn4D,
15\% of the samples when training the teacher and the causal initialisation, whose source camera moves by up to
20$^\circ$ and 2\,m.

\subsection{Teacher training details}
\label{sec:appendix:teacher}
The teacher is fine-tuned from the released ReCamMaster weights~\cite{bai2025recammaster}. As in every stage, only the
self-attention layers, the camera encoder and the camera projector are trained. The loss is Wan2.1's flow-matching
objective, with one timestep per sample drawn uniformly from its 1{,}000-step training schedule and its timestep
weighting. On 80\% of the steps both views are noised and supervised (text-to-multi-view); on the other 20\% the
source view stays clean and only the target view is supervised (re-angling), as ReCamMaster is trained.

\paragraph{Optimisation.} AdamW with learning rate $5\times10^{-5}$, a linear warm-up over the first 100
steps and no decay, and an EMA of the weights with decay 0.998. Clips are 81 frames at $832\times480$, with an
effective batch size of 16 two-view clips.

\paragraph{Schedule.} The teacher was trained for 12{,}550 steps in total (about 195k two-view clips), as a
sequence of continued runs, each adding data to the mixture of the previous one:
(i)~2{,}000 steps of re-angling on SynCamVideo view pairs, the run that also gives the fine-tuned ReCamMaster
baseline of \cref{tab:reangle} (\cref{sec:appendix:eval});
(ii)~3{,}000 steps adding text-to-multi-view generation, and then DL3DV-10K;
(iii)~1{,}500 steps adding UltraVideo;
(iv)~3{,}550 steps adding MultiCamVideo and then Syn4D, which completes the mixture of
\cref{sec:appendix:dataset_details} that the rest of the teacher's training and all later stages use;
(v)~2{,}500 steps of short-clip fine-tuning, below. The EMA weights at the end of (v) are the teacher.

\paragraph{Short-clip fine-tuning.} For the final 2{,}500 steps of teacher training, half of the clips are short:
one, two or three chunks, i.e.\ 9, 21 or 33 frames (3, 6 or 9 latent frames per view), with probabilities 0.2, 0.2
and 0.1; the other half are full 81-frame clips. A third of the short clips are the opening of a training clip. The
other two thirds start mid-clip: they are taken from MultiCamVideo windows in which the target camera is already
moving at the window's first frame, because MultiCamVideo clips cut from their start show a camera that has barely
begun to move.
The causal initialisation uses the same short clips (\cref{sec:method:student}); \cref{tab:ablation} shows the
effect of this preparation.

\begin{figure*}[tp]
\centering
\includegraphics[width=0.8\textwidth]{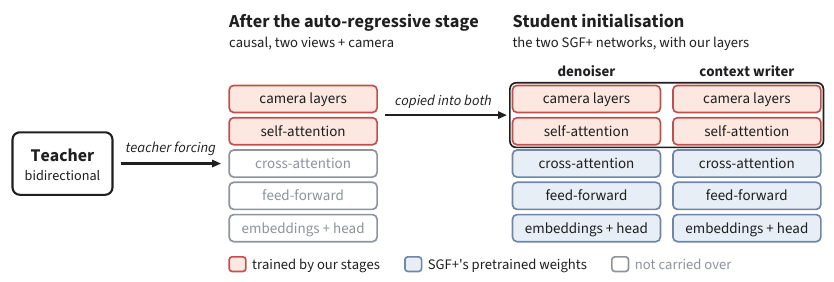}
\caption{\textbf{The student starts as the two SGF+ networks with our camera and self-attention layers
copied into both.}
An auto-regressive stage first adapts the bidirectional teacher to chunkwise causal generation with teacher
forcing. The layer groups that our stages train, the camera encoder and projector (``camera layers'') and the
self-attention layers, which carry the cross-view attention, are then copied from the resulting causal model into the
denoiser and the context writer of SGF+~\cite{su2026sgf+} (outlined). Each of the two networks keeps all its other SGF+ weights,
such as cross-attention, feed-forward, the embeddings and the output head. SGF+ itself is a single-view model with no
camera layers. Red: trained by our stages; blue: SGF+'s pretrained weights, kept as they are; grey: not carried over to the
student. The layer groups are listed in no particular order.}
\label{fig:hybrid_init}
\end{figure*}

\subsection{Distillation details}
\label{sec:appendix:dmd_trajectories}

\paragraph{Camera trajectories.} DMD reads no ground-truth
	target video, so the camera of every sample, in
text-to-multi-view and in re-angling, is drawn from a
distribution that we specify; the datasets supply only the text
prompts and, on re-angling steps, the source clips.
Each sample is either static or moving.
A static sample holds one relative
pose for all 81 frames: half of them are camera pairs
of the SynCamVideo rigs, half static offsets on an orbit around
the scene. A moving target camera moves at
one fixed angular velocity; it turns at $0.75^\circ$ per frame in an arbitrary
azimuth--elevation direction or, in 30\% of moves, dollies at 3.75\,cm per frame,
and it may start, stop and rest at
random times within the clip. Training has two phases.
For the first 1350 iterations, 60\% of the samples are
moving. For the last 300, 30\% are moving, and every
moving trajectory is a single straight turn from the first frame
to the last, without rests or dollies: continued training
on the first distribution made fixed target cameras turn
slowly over long rollouts, and the second phase keeps them fixed.

\paragraph{Optimisation.} Each rollout is an 81-frame two-view video,
	and the student is rolled out exactly as it is sampled
	at inference: four denoising steps per chunk, an attention window of 12
	latent frames per view, one of them a sink chunk. As in Self
	Forcing~\cite{huang2026self}, one exit step is drawn per rollout and
	shared by all its chunks. The frozen teacher, with classifier-free
	guidance scale 4 against the evaluation's negative prompt, scores the
	whole re-noised two-view rollout at one noise level, drawn from a
	shifted distribution clamped to $[0.02, 0.98]$. The critic starts as a
	copy of the teacher. Student and critic train the same parameter subset
	as every other stage, each with its own AdamW optimiser on fp32 master
	weights: learning rates $2\times10^{-6}$ and $4\times10^{-7}$, five
	critic updates per student update, gradient-norm clipping at 10. Every
	update averages 9 rollouts (3 GPUs $\times$ 3 accumulated micro-batches
	of one). We keep an exponential moving average of the student with
	decay 0.99, from iteration 200, and report it. The 1650 iterations
	count critic and student updates together, so the student is updated
	275 times; on three B200 GPUs the two phases take roughly 26 hours.

\subsection{GRPO details}
\label{sec:appendix:grpo}

Each GRPO step samples a group of $K = 8$ rollouts for one prompt and one camera request.
We train with a learning rate of $10^{-5}$, and a KL coefficient of $0.05$ between the policy's
and the frozen initial student's Gaussian denoising kernels keeps the policy close to the
distilled student.

The two errors in the reward of \cref{eq:grpo_reward} are
\begin{equation}
  \begin{aligned}
    \Delta_{\rmR} &= \arccos\!\Big(\tfrac{\mathrm{tr}(\rmR^{*\top}\hat{\rmR}) - 1}{2}\Big), \\
    \Delta_{\vt} &= \arccos\!\Big(\tfrac{\hat{\vt}^{\top}\vt^{*}}{\|\hat{\vt}\|\,\|\vt^{*}\|}\Big),
  \end{aligned}
  \label{eq:grpo_reward_errors}
\end{equation}
both in degrees. $\Delta_{\rmR}$ is the angle of the relative rotation $\rmR^{*\top}\hat{\rmR}$,
i.e.\ the geodesic distance between the requested and estimated rotations on $SO(3)$, and
$\Delta_{\vt}$ is the angle between the requested and estimated translation directions.

The reward of \cref{eq:grpo_reward} needs special handling in two cases. If the target view is a near-duplicate of the source
view, the observed translation is close to zero and its direction is undefined: whenever the
requested pose has a baseline but the observed baseline is below $0.2\%$ of the median scene
depth, we set $\Delta_{\vt} = 90^{\circ}$, so that collapsing the two views onto one camera is
penalised rather than rewarded with an arbitrary direction. If the requested pose has no
translation, the $\Delta_{\vt}$ term is dropped.

GRPO starts from the EMA weights of the distilled student. Each rollout is one chunk (3 latent frames, 9 video
frames per view), generated with the deployed four-step sampler (noise levels 1, 0.9375, 0.8333 and 0.625) and the
same 12-frame attention window and sink as at inference. Prompts, re-angling sources (20\% of the steps) and camera
requests are drawn as in the second phase of distillation (\cref{sec:appendix:dmd_trajectories}); over a single chunk a
moving request turns by at most $6^\circ$. Each of three GPUs samples one group per step, and the three groups are
reduced into one update of 24 rollouts. A group whose rewards have a standard deviation below $0.5^\circ$, the noise
floor of the pose estimator, carries no signal and its advantages are set to zero. We use AdamW on fp32 master weights
with gradient-norm clipping at 1.0, and keep an exponential moving average of the denoiser with decay 0.99 from step 25;
we train for 1000 steps, which takes about three hours on three B200 GPUs (about 11\,s per step:
3\,s for the rollouts, 3.6\,s for the reward and 4.3\,s for the update).

\subsection{Frame-quality DMD details}
\label{sec:appendix:fq_dmd}
Stage 4 initialises the student and its EMA from the EMA weights of the GRPO model, and the critic from the
Stage-2 critic; the frozen teacher and its guidance are those of Stage 2. The data mixture is
that of Stage 2, and the cameras those of its second phase: 30\% of the samples are moving, each a single straight
turn at $0.75^\circ$ per frame (\cref{sec:appendix:dmd_trajectories}). We train for 2000 iterations, counted as in
Stage 2, with every update averaging 8 rollouts, and report the EMA weights. All other settings are those of Stage 2.

\subsection{Evaluation details}
\label{sec:appendix:eval}

\paragraph{Text-to-multi-view, fixed cameras (\cref{tab:t2mv_fixed}).}
We first evaluate the setting used by prior works
SynCamMaster~\cite{bai2025syncammaster} and
MV-Forcing~\cite{fiebelman2026mv}.
We adopt MV-Forcing's protocol:
its 100 text prompts,
the same three relative camera configurations ($30^\circ$ azimuth orbit, $20^\circ$
elevation change and camera dolly), and its evaluation code, which estimates the relative pose
between the two views at every fourth frame with GIM~\cite{shen2024gim} matches and an essential matrix.
All rows, including the baselines, are generated and scored by us.
MV-Forcing's paper reports RotErr and TransErr divided by two, which its authors confirmed to us; we report
them undivided, in degrees, as the evaluation code returns them. Doubled, the MV-Forcing row of its Table 1
(7.28 / 16.52) is close to our measurement of the released model (7.43 / 15.39). Its SynCamMaster row is
not comparable with ours: the authors told us it was evaluated on a different, synthetic prompt set.

\paragraph{Video re-angling (\cref{tab:reangle}).}
Conditioned on a source video, \shortname re-renders it from a new camera.
We compare with ReCamMaster~\cite{bai2025recammaster} and ReDirector~\cite{park2026redirector}, which re-render
implicitly, and with the few-step FlashRender~\cite{park2026flashrender}. The released ReCamMaster and ReDirector are
trained on camera trajectories that start at the source camera (\cref{sec:method:training}), so a target camera held
at a fixed offset from the first frame is outside their training distribution. We therefore fine-tune both from their released weights for 2{,}000 steps on
SynCamVideo~\cite{bai2025syncammaster} view pairs, whose cameras are static and so differ from the first frame on
(learning rate $5\times10^{-5}$, effective batch size 8, EMA 0.998), and report the fine-tuned models.
This follows the recipe MV-Forcing uses to adapt ReCamMaster for its own re-angling comparison
(2{,}000 iterations on SynCamVideo view pairs~\cite{fiebelman2026mv}), which we apply to ReDirector as well.
FlashRender is
used as released: it is trained on SynCamVideo as well, so fixed offsets are within its training distribution.
The source videos are 32 held-out real clips from UltraVideo~\cite{xue2025ultravideo} with
static cameras. They are held out at the level of the original video: no clip of the same
source video appears in our training data. Since a dataset's ``static camera'' label is not
reliable, we verify each clip by fitting homographies between its first frame and later
frames, and keep only clips whose camera drifts by less than $1^\circ$ over the 81 frames
used. Each clip is re-rendered from the three fixed viewpoints of the evaluation rig of
\cref{tab:t2mv_fixed} (30$^\circ$ azimuth, 20$^\circ$ elevation and a dolly), so the camera
setup is that of the text-to-multi-view evaluation with one view given instead of generated:
96 re-rendered videos per method. We report VBench quality~\cite{huang2024vbench} and the rotation
and translation error of each output frame relative to the corresponding source frame, estimated as in
\cref{tab:t2mv_fixed} and averaged over the three viewpoints. The lenses of the source
videos are unknown, so the pose estimator assumes the rig's intrinsics for every method;
the errors are therefore not directly comparable with those of \cref{tab:t2mv_fixed}.
For a streaming application the relevant cost is the latency to the first output
frame, which for bidirectional methods includes receiving the whole source video.

\paragraph{Metrics.}
Visual quality uses three VBench dimensions~\cite{huang2024vbench}, each view scored as its
own video: Aesthetic Quality, Subject Consistency and Dynamic Degree. Subject Consistency is
maximised by a static video and is therefore read beside Dynamic Degree. We do not report
FID or FVD: MV-Forcing's reference set is not public, and at 100 videos the Fr\'echet
distances are dominated by their small-sample bias. View synchronisation uses MV-Forcing's
matched-pixel count and CLIP-V; both increase as the two views become more alike, and are
maximised by generating the same video twice, so they are only meaningful beside RotErr.
TransErr is the angle, in degrees, between the estimated and requested translation directions.

\paragraph{Timing.}
All timings are measured on one B200 with model loading excluded, every model resident on the GPU and
CPU-side work limited to 8 threads, including, for FlashRender and ReDirector, their ViPE pose estimation and BLIP-2
captioning; the teacher and ReCamMaster were timed with the default thread count, which changes the time of these
GPU-bound models by about 2\%. Captions are computed beforehand for every method. Frames are decoded chunk by chunk
as they are generated, in text-to-multi-view and in re-angling. \shortname is timed with its final checkpoint; its
timings and MV-Forcing's are medians over three prompts (three held-out clips for re-angling), and MV-Forcing is run
in its interleaved view order (\cref{tab:streaming}). In re-angling, each source chunk is encoded only when it
arrives; replacing every source frame after a chunk leaves all earlier output chunks bit-identical. The timed runs
decode with the exact, untiled VAE, whereas the evaluated videos were decoded with its tiled approximation; the two
differ by a mean of 0.2/255 in text-to-multi-view and about 2/255 in re-angling, where the source is also encoded
tiled. For the bidirectional methods, latency equals the total time, since no frame exists before the end; for
re-angling it excludes the time to receive the source video.
Likewise, \shortname's re-angling latency of 0.80\,s is counted from the arrival of the first source chunk. That
chunk holds the first 9 frames, which a 16\,fps camera delivers over 0.56\,s, so the time from capturing the first
source frame to the first output frame is about 1.4\,s.
Once its attention window is full, \shortname re-angles at a steady 8.1 frames per second on the same B200,
against 7.6 in text-to-multi-view (\cref{tab:streaming}).

\end{document}